%% file: main.tex
\documentclass{lvreport}
\input{preamble}

\title{Dual-Sim: Interlocked Physical-Generative World Simulator\\for Robotic Manipulation}
\shorttitle{Dual-Sim}
\date{}

\author{Chen Gao\inst{1,*}\and Ke Jin\inst{1,*}\and Yuhang Zheng\inst{1,2,*}\and
  Xiangrun Meng\inst{1}\texorpdfstring{\\}{, }%
  Tianye Zhou\inst{1}\and Zekai Huang\inst{1}\and
  Jiayi Luo\inst{1}\and Jingxiang Guo\inst{1}\and Weize Li\inst{1,2}\texorpdfstring{\\}{, }%
  Yujie Zang\inst{1}\and Wei Huang\inst{1}\and Xiaobin Hu\inst{1}\and
  Yue Liao\inst{1,\textdagger}\and Shuicheng Yan\inst{1,2,\textdagger}}

\newcommand{\authorsep}{\enspace\textperiodcentered\enspace}
\affiliation{\inst{1}\,National University of Singapore\authorsep\inst{2}\,Romoya Inc}
\contact{\inst{*}\,Equal contribution\authorsep\inst{\textdagger}\,Corresponding authors}
\projectpage{https://dual-sim-project.github.io/}{https://dual-sim-project.github.io/}

\begin{document}
\maketitle

\noindent\hspace*{5mm}\begin{minipage}{\dimexpr\linewidth-10mm\relax}
\centering
\includegraphics[width=\linewidth]{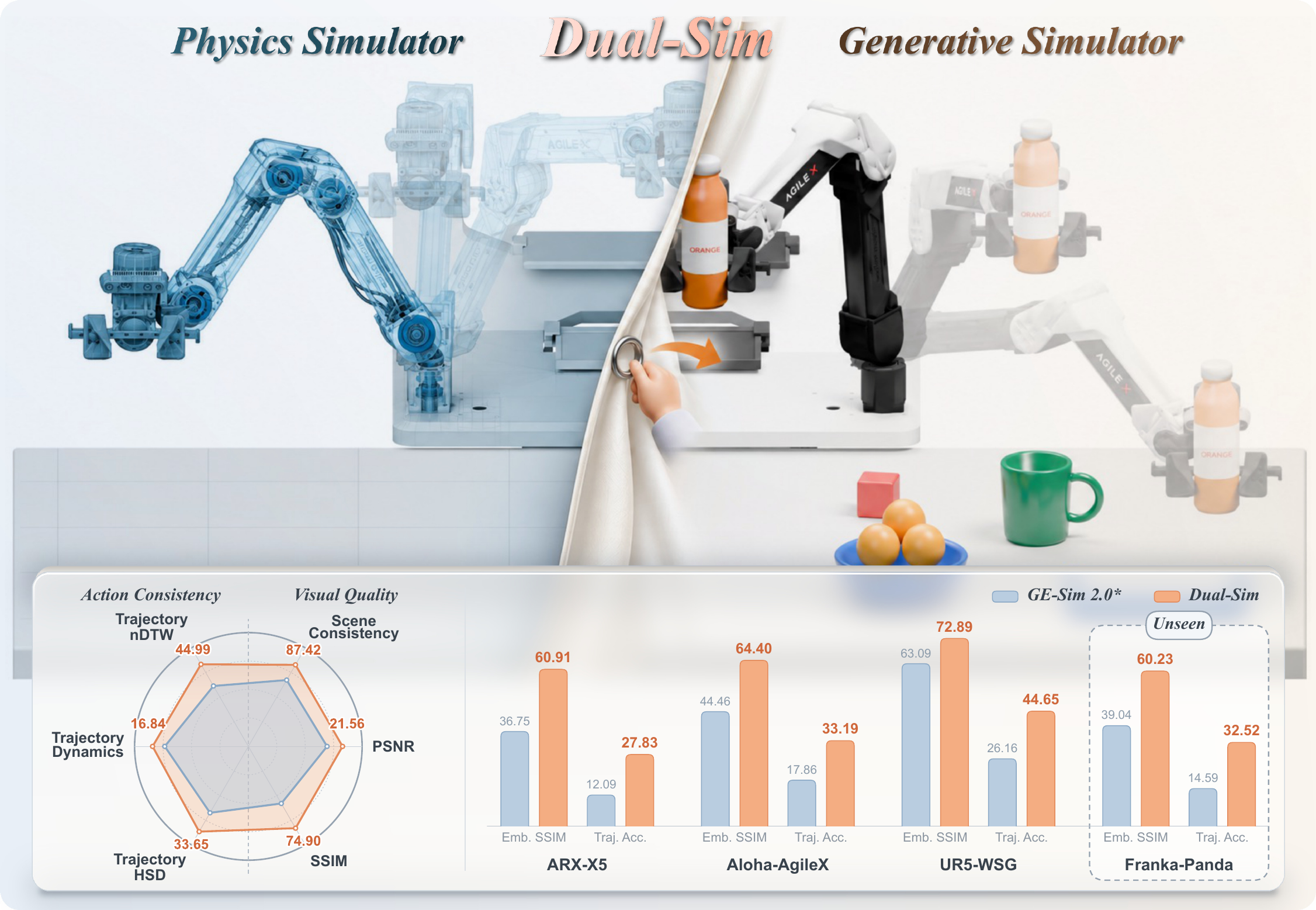}
\captionof{figure}{
We introduce \emph{\textbf{Dual-Sim}}, a world simulator that interlocks a physics simulator and a generative simulator, combining kinematic and visual fidelity simultaneously.
Dual-Sim achieves superior action following and accurate proprioception states, and can even generalize zero-shot to unseen embodiments, serving as a faithful world simulator for policy evaluation and training.}
\label{fig:teaser}
\end{minipage}

\begin{abstract}
\input{sec/0_abstract}
\end{abstract}

\input{sec/1_introduction}
\input{sec/2_related}
\input{sec/3_method}
\input{sec/4_experiment}
\input{sec/5_conclusion}

\Needspace{6\baselineskip}
\begingroup
\small
\bibliographystyle{IEEEtran}
\bibliography{references}
\endgroup
\clearpage

\input{sec/appendix}

\end{document}

%% file: preamble.tex
\usepackage{needspace,xspace,enumitem,wrapfig,adjustbox,makecell,multirow}
\newcommand{\fittable}[1]{\adjustbox{max width=\linewidth}{#1}}
\let\citep\cite
\input{math_commands}

\newcommand{\ie}{\emph{i.e.}\xspace}
\newcommand{\eg}{\emph{e.g.}\xspace}

%% file: math_commands.tex
\usepackage{amsmath,amsfonts,bm}

\def\eqref#1{equation~\ref{#1}}

\def\1{\bm{1}}

\DeclareMathAlphabet{\mathsfit}{\encodingdefault}{\sfdefault}{m}{sl}
\SetMathAlphabet{\mathsfit}{bold}{\encodingdefault}{\sfdefault}{bx}{n}

%% file: sec/0_abstract.tex
Action-conditioned video world models, \ie, world simulators, predict future videos of a robot executing given actions, offering a photorealistic environment for robotic manipulation.
However, three limitations remain in existing methods: (1) generated robot motion gradually drifts from the given actions over long horizons; (2) each new embodiment requires a separately fine-tuned model; and (3) the proprioceptive state needed for policy training and evaluation is missing or inaccurate.
In contrast, a physics simulator explicitly computes robot kinematics and states for any specified embodiment, naturally compensating for these limitations.
To this end, we present Dual-Sim, a world simulator that interlocks a physics simulator with a generative simulator, combining the former's kinematic fidelity with the latter's visual realism. Specifically, Dual-Sim casts world prediction as a conditional transport from simulated kinematics to the target video and proprioceptive state. This transport is learned by a video-state Mixture-of-Transformers, whose video and state experts exchange features along a shared flow to predict both modalities jointly. We further propose kinematic seeding, which replaces the Gaussian flow source with a noisy inversion of the simulated kinematics, so that the generative simulator refines the robot and completes the scene rather than imagining the future from scratch.
Dual-Sim surpasses existing methods in long-horizon action following, zero-shot cross-embodiment generalization, and proprioceptive state accuracy. Closed-loop experiments further demonstrate its utility for real-world policy evaluation and training data generation.%

%% file: sec/1_introduction.tex
\section{Introduction}

Robot foundation models, including Vision-Language-Action (VLA) models~\citep{zitkovich2023rt,kim2024openvla,bjorck2025gr00t,li2024cogact,qu2025spatialvla,shukor2025smolvla,kim2025fine,gao2026octonav,gao2023room} and World Action Models (WAMs)~\citep{kim2026cosmos,ye2026world,team2026motubrain}, are advancing robotic manipulation.
However, model training and evaluation remain bound to the physical world, making them slow, costly, and hard to reproduce.
Physics simulators (\eg, Isaac Sim)~\citep{makoviychuk2021isaac} offer a scalable solution, yet their rendering and complex physics (\eg, deformable objects and soft contact) still fall short of the fidelity of the real world, thereby creating a sim-to-real gap.

Recently, world simulators, \ie, action-conditioned video world models, have emerged as a promising alternative~\citep{qiu2026ge,gu2026geniworld, team2026gigaworld,wang2026interactive}.
They take an initial observation and actions to generate future robot videos.
Trained on large-scale videos~\citep{wan2025wan,agarwal2025cosmos}, they acquire rich visual knowledge and produce photorealistic scenes without manual asset or scene creation.
However, current world simulators still fall short in three aspects.
(1) \emph{Long-horizon action following.} Existing methods learn robot motion purely from data and struggle to keep it aligned with the given actions, especially over long horizons.
(2) \emph{Cross-embodiment adaptation.} Because embodiments differ in degrees of freedom, kinematics, and geometry, an action-to-motion mapping learned for one robot does not transfer to another. Consequently, existing methods require per-embodiment fine-tuning and cannot generalize zero-shot to unseen embodiments.
(3) \emph{Proprioceptive state.} Existing methods produce video alone, whereas a VLA or WAM policy requires proprioceptive states for closed-loop rollout. Even when recent methods~\citep{qiu2026ge} predict states, they must infer them from generated pixels where robot motion resides, often yielding inaccurate estimates.
In fact, these limitations share a single cause.
For existing methods, the robot lacks an explicit representation, so its motion exists only in pixel space and is learned purely from raw training data without physical grounding.

In contrast, a physics simulator models the robot explicitly.
It represents the embodiment as a kinematic structure and directly computes robot motion from the given actions.
Therefore, the motion follows the actions precisely at every step and does not drift over long horizons.
Moreover, it applies to any embodiment with specified kinematics without per-embodiment training, and directly computes the proprioceptive state rather than estimating it from pixels.

Based on these insights, we introduce \textbf{Dual-Sim}, a world simulator that interlocks a physics simulator and a generative simulator (Fig.~\ref{fig:teaser}).
Intuitively, the physics simulator governs the robot side. It provides a sim-video and a sim-state, \ie, a rendered video of the robot and its proprioceptive state at every frame, capturing robot motion and structure.
The generative simulator governs the world side, rendering the scene with photorealism and object dynamics while refining robot appearance.
Together, they bridge kinematic and visual fidelity in a unified simulator.

More technically, Dual-Sim reformulates world prediction from pure generation into an editing problem.
Existing methods transport Gaussian noise to the future video.
Dual-Sim instead treats the sim-video and sim-state as a strong kinematic prior and directly transports them to the target video and state.
We design the generative simulator as a video-state Mixture-of-Transformers, in which a video expert predicts the video and a state expert predicts the proprioceptive state.
The two experts keep separate weights, exchange features in every layer, and share a single flow, so that the video and the state are predicted jointly.
Both experts start from this prior rather than from noise, conditioned on the observation history, the state history, and the actions.
To construct these transport sources, we propose kinematic seeding.
For the video expert, it inverts the sim-video inside the robot mask with a small amount of noise and fills the outside with pure noise. The small amount of noise leaves room to refine the texture and appearance of the robot, and to adjust the motion where contact changes it.
For the state expert, it inverts the sim-state to the same noise level.
The flow therefore starts from these priors and generates what the physics simulator leaves out, \ie, objects, background, and their interactions with the robot.

Experimentally, Dual-Sim achieves higher visual quality and action consistency than baselines, \eg, trajectory nDTW is $17\%$ higher.
A single Dual-Sim model handles multiple embodiments and even generalizes zero-shot to unseen ones, achieving $2.2\times$ the trajectory accuracy of the baseline.
Its proprioceptive state is also more accurate, reducing per-joint MAE by $8.5\%$ relative to the baseline.
As a policy evaluator, Dual-Sim yields policy success rates that correlate with those in the real world at a Pearson coefficient of $0.92$ across five tasks and three VLA policies.
As a source of training data, Dual-Sim raises the success rate of $\pi_0$ from $37.7\%$ to $79.5\%$ in the real world.

Our main contributions are summarized as follows:
\begin{itemize}[leftmargin=*,nosep]
    \item We introduce Dual-Sim, a world simulator that interlocks a physics simulator with a generative simulator through the sim-video and the sim-state, casting world prediction as a conditional transport from simulated kinematics to the target video and proprioceptive state.
    \item We design a video-state Mixture-of-Transformers framework, in which a video expert and a state expert produce a joint velocity field via a shared flow, so that the video and state modalities are predicted jointly and remain consistent with each other.
    \item We devise a kinematic seeding mechanism, which replaces the Gaussian source of the flow with a mask-gated inversion of sim-video and sim-state, allowing the generative simulator to refine the robot and complete the scene.
    \item Extensive experiments show that Dual-Sim surpasses existing methods in action following, cross-embodiment generalization, and proprioceptive state prediction, and further demonstrate its utility in closed-loop VLA policy evaluation and training data generation.
\end{itemize}

%% file: sec/2_related.tex
\section{Related Work}
\label{sec:related}
\paragraph{Physics Simulators} have been the primary platform for robot learning.
MuJoCo~\citep{todorov2012mujoco}, PyBullet~\citep{coumans2016pybullet}, and SAPIEN~\citep{xiang2020sapien} integrate rigid-body dynamics with contact.
Isaac Gym~\citep{makoviychuk2021isaac}, ManiSkill3~\citep{TaoS-RSS-25}, and Genesis~\citep{authors2024genesis} add high-fidelity rendering and deformable-body simulation.
There are also manipulation benchmarks built on these simulators, \eg, LIBERO~\citep{liu2023libero}, BiCoord~\citep{peng2026bicoord}, and RoboTwin~\citep{chen2026robotwin}.
However, in simulation, both the rendered appearance and the contact dynamics still deviate from the real world, leading to the sim-to-real gap.
Dual-Sim instead restricts the physics simulator to its strength, robot kinematics, and delegates scene generation and contact dynamics to the generative simulator, allowing the physics and generative simulators to leverage their complementary capabilities.
\paragraph{Action-Conditioned World Models} predict future robot observations given an action sequence. Existing methods mainly differ in how the actions are injected into the generation model.
(1) \emph{Numerical vectors.} Methods encode end-effector poses or joint values as vectors and inject them through cross-attention or adaptive normalization, as in IRASim~\citep{zhu2025irasim} and Ctrl-World~\citep{guo2026ctrl}.
(2) \emph{Semantics.} DreamGen~\citep{jang2025dreamgen} conditions on text instructions and ORV~\citep{yang2026orv} on 4D occupancy.
(3) \emph{2D visual prompts.} EnerVerse-AC~\citep{jiang2025enerverse} and GE-Sim 2.0~\citep{qiu2026ge} project end-effector poses onto the image, VAP~\citep{wang2025precise} renders skeletons, BridgeV2W~\citep{chen2026bridgev2w} and Kinema4D~\citep{xu2026kinema4d} render robot masks and pointmaps, and MVA~\citep{alzayer2026masked} and GeniWorld~\citep{gu2026geniworld} condition on visual actions.
Unlike these methods that treat prompts merely as conditioning signals and omit proprioceptive states, Dual-Sim uses a physics simulator to execute actions and construct a strong kinematic prior, reformulating world prediction as a conditional transport from the simulated robot to the target photorealistic video and proprioceptive state.

%% file: sec/3_method.tex
\section{Method}
\label{sec:method}

\subsection{Dual-Sim Framework}
\label{sec:dualsim-framework}
\paragraph{Problem Formulation.}
World simulators predict how the robot evolves under a sequence of actions.
We set the current step to $0$ and the future spans steps from $1$ to $T$.
The input is a context $c=(O_{\leq 0},q_{\leq 0},A)$, where $O_{\leq 0}$ is the observation history ending at the current observation $O_0$, $q_{\leq 0}$ is the proprioceptive state history ending at the current state $q_0$, and $A=[a_1,\ldots,a_T]$ is the action sequence for the next $T$ steps.
Given the context $c$, our goal is to learn a world simulator $\mathcal W$ that jointly predicts the future video $V_{1:T}$ and the future proprioceptive state $q_{1:T}$ together as
\begin{equation}
    (\widehat V,\,\widehat q)=\mathcal W\!\left(O_{\leq 0},\,q_{\leq 0},\,A\right),
    \label{eq:world-simulator}
\end{equation}
where $\widehat V$ and $\widehat q$ denote the predictions of $V_{1:T}$ and $q_{1:T}$ required by VLA or WAM policies. These policies can thus be trained and evaluated in the simulator as on a real robot.
\paragraph{Framework Overview.}
Dual-Sim realizes the world simulator by coupling a physics simulator with a generative simulator, designed to complement each other (Fig.~\ref{fig:dualsim-overview}).
Specifically, the physics simulator models the robot embodiment and executes the action sequence $A$. It outputs a video of the robot, which we term the sim-video $\widetilde V$, including precise robot trajectory and robot structure.
It also directly computes the exact proprioceptive state of the robot at every simulation frame, which we term the sim-state $\widetilde q$.

We design the generative simulator to map $\widetilde V$ and $\widetilde q$ to the target video and proprioceptive state conditioned on $c$.
Specifically, we formulate this mapping as a conditional transport seeded by $\widetilde V$ and $\widetilde q$ (Sec.~\ref{sec:world-transport}), and parameterize it with a video-state Mixture-of-Transformers that predicts both modalities jointly (Sec.~\ref{sec:mot-architecture}).
By anchoring the generative flow to the simulated kinematics, Dual-Sim preserves accurate robot motion while synthesizing photorealistic scenes and contact-aware refinements.
\input{figures/overview}
\paragraph{Physics Simulator.}
We instantiate the physics simulator with Isaac Sim~\citep{makoviychuk2021isaac}, which simulates the required embodiment.
Given the context $c$ and action sequence $A$, it executes each action from the current state $q_0$ and simulates the robot motion.
It then renders the robot into three camera views, \ie, a head view and two wrist views, with a blank background, yielding the sim-video $\widetilde V$ alongside a binary robot mask $M$.
Note that $M$ is directly available from the simulator without extra annotation cost.
Meanwhile, the sim-state $\widetilde q$ is directly computed from the simulated joint kinematics.
Thus, the sim-video carries the motion, structure, and appearance of the robot, and the sim-state carries its exact joint-space configuration, providing an explicit kinematic prior for subsequent generation.
\paragraph{Generative Simulator.}
Given the sim-video $\widetilde V$, sim-state $\widetilde q$, and robot mask $M$ from the physics simulator, it predicts the future video $\widehat V$ and proprioceptive state $\widehat q$:
\begin{equation}
    (\widehat V,\widehat q)=\mathcal G_\theta\big(\widetilde V,\widetilde q,M;\,c\big),
    \label{eq:generative-simulator}
\end{equation}
where $\theta$ denotes the learnable parameters.
Specifically, we cast $\mathcal G_\theta$ as a conditional transport via kinematic seeding (Sec.~\ref{sec:world-transport}), and realize it with a video-state Mixture-of-Transformers (Sec.~\ref{sec:mot-architecture}), where the video expert generates $\widehat V$ and the state expert generates $\widehat q$.
The two experts keep separate weights yet exchange features across all layers:
\begin{equation}
    \begin{gathered}
    \widehat V=\mathcal G^{V}_\theta\big(\widetilde V,M;\,c,\,H_S\big),
    \\
    \widehat q=\mathcal G^{S}_\theta\big(\widetilde q;\,c,\,H_V\big),
    \end{gathered}
    \label{eq:two-experts}
\end{equation}
where $H_V$ and $H_S$ denote the intermediate features of the video expert and the state expert.
Both experts take the sim-video and the sim-state as a strong prior and refine them rather than generating from scratch.
The video expert keeps the given robot motion, refines the robot appearance, and completes the objects and scenes, guaranteeing photorealism.
The state expert keeps the joint configuration and refines it where the interaction alters the motion.
Exchanging $H_V$ and $H_S$ ties the two refinements to the same interaction, enabling joint prediction of the video and state.

\subsection{World Prediction via Kinematic Seeding}
\label{sec:world-transport}
We now describe how the conditional transport in Eq.~\ref{eq:generative-simulator} is realized.
Existing generative simulators transport Gaussian noise to the future video and inject the actions as conditioning.
Dual-Sim instead transports a hybrid source built from the sim-video $\widetilde V$ and the sim-state $\widetilde q$.
The transport thus takes $\widetilde V, \widetilde q$ as strong priors, and generates what the physics simulator leaves out, \ie, objects, background, and their interactions with the robot.
We adopt a frozen pretrained video encoder $\mathcal E$ and decoder $\mathcal D$.
The encoder maps the sim-video to $\widetilde z=\mathcal E(\widetilde V)$, and the robot mask $M$ is aligned to the grid of $\widetilde z$.
For simplicity, the video feature and the state are formulated as one joint variable $x=(z,q)$.
\paragraph{Hybrid Source Construction.}
The source $x_{\mathrm{src}}=(z_{\mathrm{src}},q_{\mathrm{src}})$ is the joint variable at the start of the transport.
We obtain it by inverting $\widetilde V$ and $\widetilde q$, \ie, by adding noise.
For the video, kinematic seeding inverts the sim-video inside the robot mask and fills the outside with pure noise,
\begin{equation}
    \begin{aligned}
    z_{\mathrm{src}}&=M\odot\big(\alpha\widetilde z+(1-\alpha)\epsilon_V\big)\\
    &\quad +(1-M)\odot\epsilon_V,\\
    &\epsilon_V\sim\mathcal N(0,I).
    \end{aligned}
    \label{eq:video-source}
\end{equation}
For the state modality, kinematic seeding likewise inverts the sim-state to the exact same noise level $\alpha$,
\begin{equation}
    q_{\mathrm{src}}=\alpha\widetilde q+(1-\alpha)\epsilon_S,
    \qquad
    \epsilon_S\sim\mathcal N(0,I),
    \label{eq:state-source}
\end{equation}
where $\epsilon_V$ and $\epsilon_S$ are independent and $\alpha\in(0,1)$ is close to $1$, so that the source stays close to the outputs of the physics simulator.
We invert rather than copy these outputs for two reasons.
First, the inversion leaves room to correct the appearance of the robot.
Second, it allows the motion to be adjusted where contact or interaction changes it.
\input{figures/transport}
\paragraph{Conditional Transport.}
As shown in Fig.~\ref{fig:conditional-transport}, starting from the source, the joint variable $x_\tau=(z_\tau,q_\tau)$ evolves over the flow time $\tau\in[0,1]$ under a learned conditional velocity field $u_\theta=(u_\theta^V,u_\theta^S)$ according to the following ordinary differential equation
\begin{equation}
    \begin{gathered}
    \frac{\mathrm d z_\tau}{\mathrm d\tau}
    =u_\theta^V(x_\tau,\tau;c,M),
    \\
    \frac{\mathrm d q_\tau}{\mathrm d\tau}
    =u_\theta^S(x_\tau,\tau;c,M),
    \\
    x_{\tau=0}=x_{\mathrm{src}},
    \quad
    \widehat x=x_{\tau=1}.
    \end{gathered}
    \label{eq:editing-ode}
\end{equation}
The video velocity $u_\theta^V$ is produced by the video expert and the state velocity $u_\theta^S$ by the state expert (Sec.~\ref{sec:mot-architecture}).
Both read the current video $z_\tau$ and the current state $q_\tau$, so the two variables shape each other along the entire transport trajectory rather than being predicted in isolation.

\paragraph{Training.}
We train on collected trajectories, in which every step provides the context $c$ together with the ground-truth future video $V_{1:T}$ and state $q_{1:T}$.
Each step thus forms a training pair consisting of a source $x_{\mathrm{src}}$ (Eqs.~\ref{eq:video-source}--\ref{eq:state-source}) and a target $x=(z,q)$ with $z=\mathcal E(V_{1:T})$ and $q=q_{1:T}$.
Conditional flow matching connects each source--target pair along a straight linear path with constant velocity:
\begin{equation}
    x_\tau^{\mathrm{pair}}=(1-\tau)x_{\mathrm{src}}+\tau x,
    \qquad
    u^{*}=x-x_{\mathrm{src}},
    \label{eq:paired-flow}
\end{equation}
with video and state components $u^{*V}=z-z_{\mathrm{src}}$ and $u^{*S}=q-q_{\mathrm{src}}$.
We regress both predicted velocity components of Eq.~\ref{eq:editing-ode} onto the target velocity $u^{*}$ along this path:
\begin{equation}
    \mathcal L
    =\mathbb E\!\left[
        \tfrac12\big\langle(\delta^V)^2\big\rangle_M
        +\tfrac12\big\langle(\delta^V)^2\big\rangle_{1-M}
        +\big\langle(\delta^S)^2\big\rangle
    \right],
    \label{eq:transport-objective}
\end{equation}
where $\delta^V=u_\theta^V(x_\tau^{\mathrm{pair}},\tau;c,M)-u^{*V}$ and $\delta^S=u_\theta^S(x_\tau^{\mathrm{pair}},\tau;c,M)-u^{*S}$ are the velocity errors, $\langle\cdot\rangle_M$ and $\langle\cdot\rangle_{1-M}$ average over latent positions inside and outside the robot mask, and $\langle\cdot\rangle$ averages over the $T$ steps.
The expectation is over trajectories, the source noise $(\epsilon_V,\epsilon_S)$, and $\tau\sim\mathcal U[0,1]$.
The visual error is averaged inside and outside the mask separately with equal weight, since the robot covers only a small part of the frame and its supervision would otherwise shrink with its image area.

\subsection{Video-State Mixture of Transformers}
\label{sec:mot-architecture}
As shown in Fig.~\ref{fig:dualsim-overview}, we adopt a Mixture-of-Transformers (MoT) architecture, in which the video expert and the state expert keep separate weights but exchange features in every layer.
Both experts are conditioned on the same flow time $\tau$, so that the two velocities are integrated together along one flow.
The video expert receives the observation history and the evolving video latent, and the state expert receives the actions, the state history, and the evolving state:
\begin{equation}
    \begin{gathered}
    H_V^{(0)}=P_V\!\left([\mathcal E(O_{\leq 0});\,z_\tau\oplus M]\right),
    \\
    H_S^{(0)}=P_S\!\left([A;\,q_{\leq 0};\,q_\tau]\right),
    \end{gathered}
    \label{eq:mot-inputs}
\end{equation}
where $P_V$ embeds video patches, $P_S$ embeds action and state tokens, $[\,\cdot\,;\,\cdot\,]$ denotes concatenation along the sequence, and $\oplus$ denotes concatenation along channels.
The robot mask $M$ thus explicitly tells the video expert where the hybrid source carries the rendered robot.
\paragraph{Feature Exchange.}
Each expert is a stack of $L$ transformer blocks.
In block $l$, each expert first applies self-attention to its own tokens with its own weights, giving $\bar H_V^{(l)}$ and $\bar H_S^{(l)}$.
The two experts then exchange cross-modal features through residual cross-attention as follows:
\begin{equation}
    \begin{gathered}
    H_V^{(l)}=\bar H_V^{(l)}+\mathrm{CA}_V\!\left(\bar H_V^{(l)},\bar H_S^{(l)}\right),
    \\
    H_S^{(l)}=\bar H_S^{(l)}+\mathrm{CA}_S\!\left(\bar H_S^{(l)},\bar H_V^{(l)}\right),
    \end{gathered}
    \label{eq:mot-exchange}
\end{equation}
where $\mathrm{CA}(H,H')$ attends from the tokens of $H$ to the tokens of $H'$, and each expert finally applies its own feed-forward layer.
Through $\mathrm{CA}_S$, the state expert reads the scene context from the video features and corrects the motion where contact alters it.
Through $\mathrm{CA}_V$, the video expert reads the corrected motion from the state features and follows it in the visual prediction.
Here, $\{H_V^{(l)}\}$ and $\{H_S^{(l)}\}$ correspond to the intermediate features $H_V$ and $H_S$ in Eq.~\ref{eq:two-experts}.
After the final block, two linear heads $R_V$ and $R_S$ extract features at $z_\tau$ and $q_\tau$ and output their velocities:
\begin{equation}
    u_\theta^V=R_V\!\left(H_V^{(L)}\right),
    \qquad
    u_\theta^S=R_S\!\left(H_S^{(L)}\right).
    \label{eq:mot-outputs}
\end{equation}
Only $z_\tau$ and $q_\tau$ are transported.
The history and action tokens are clean conditioning inputs and stay fixed.
These velocities are integrated in Eq.~\ref{eq:editing-ode} to generate the predictions during inference, and are regressed onto the target $u^{*}$ in Eq.~\ref{eq:transport-objective} during training.

%% file: figures/overview.tex
\begin{figure}[t]
    \centering
    \includegraphics[width=\linewidth]{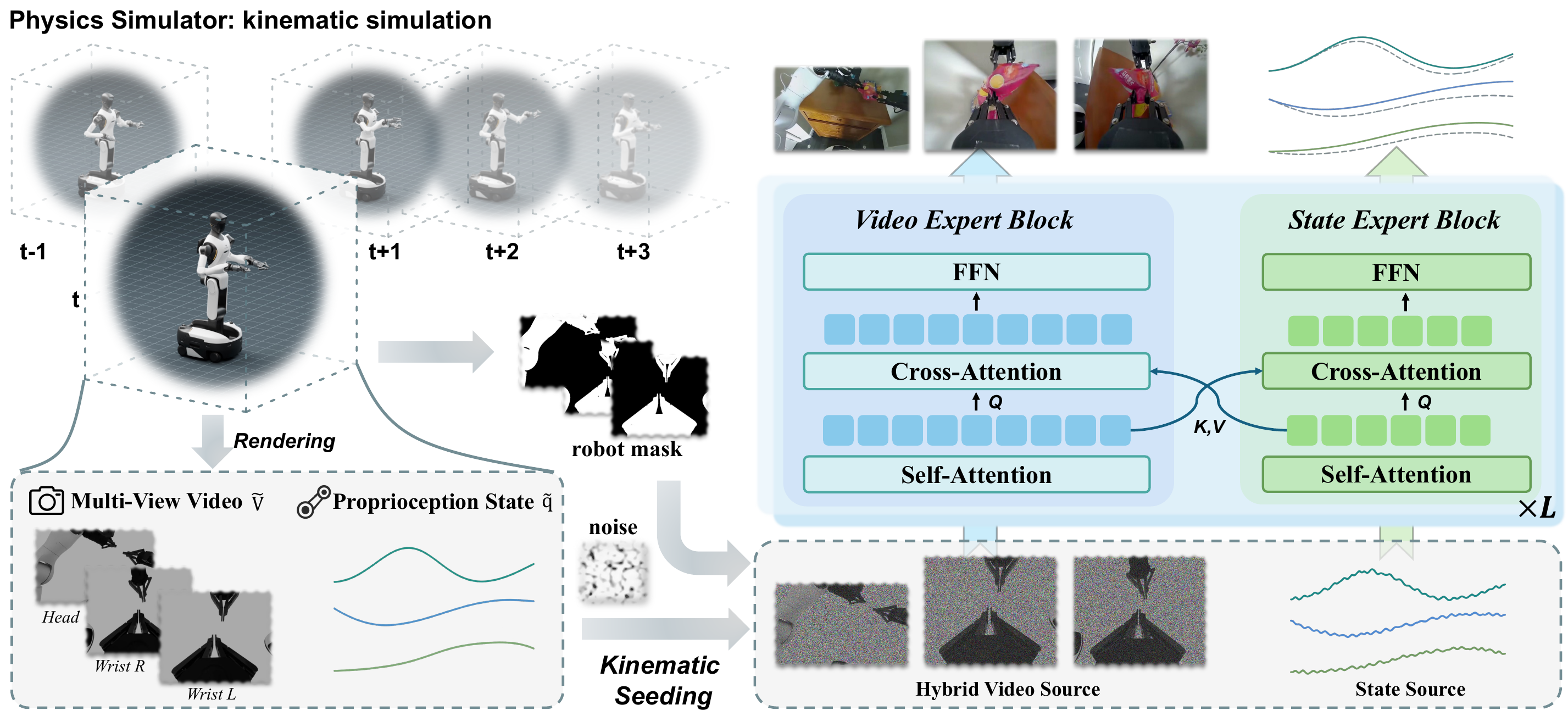}
    \caption{\textbf{Overview of Dual-Sim.}
    \textbf{Left:} The physics simulator executes actions to produce the sim-video, sim-state, and robot mask.
    \textbf{Right:} The generative simulator transports this joint source to video and state via shared flow conditioned on history.}
    \label{fig:dualsim-overview}
\end{figure}

%% file: figures/transport.tex
\begin{figure}[t]
    \centering
    \includegraphics[width=\linewidth]{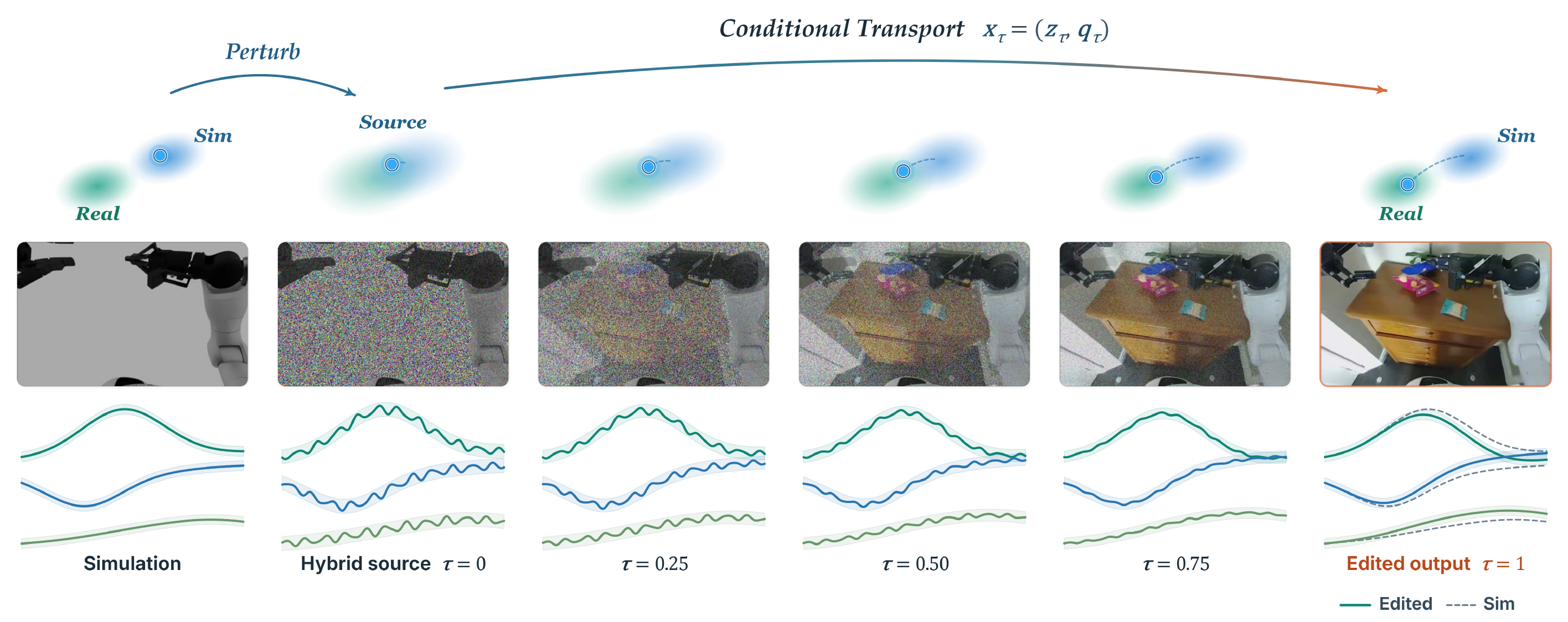}
    \caption{\textbf{World prediction as conditional transport.}
    The hybrid source of the transport is built from the sim-video and sim-state.
    Inside the robot mask $M$, the source keeps the rendered robot with a small amount of noise, and outside the mask it starts from noise.
    As $\tau$ runs from $0$ to $1$, the robot region transitions from the rendered robot to its photorealistic appearance, the remaining region evolves from pure noise to the surrounding scene, and the state transports from the sim-state to the ground-truth state.
    }
    \label{fig:conditional-transport}
\end{figure}

%% file: sec/4_experiment.tex
\section{Experiments}
We structure our evaluation around three key questions. (1) Can Dual-Sim generate visually faithful and action-consistent predictions? (2) Can a single Dual-Sim model generalize across robot embodiments, including an embodiment never observed during training? (3) Are Dual-Sim's rollouts accurate and informative enough to support the evaluation and training of real-world robot policies?

\subsection{Video-State Generation Evaluation}
\label{sec:video_generation}
\paragraph{Datasets and Baselines.}
We adopt the RichInteraction subset of AGIBOT WORLD 2026~\citep{agibotworld2026} and curate $100$ challenging episodes for evaluation.
We compare Dual-Sim with Ctrl-World~\citep{guo2026ctrl}, EnerVerse-AC~\citep{jiang2025enerverse}, DreamDojo~\citep{gao2026dreamdojo}, and GE-Sim 2.0~\citep{qiu2026ge}. GE-Sim 2.0 and EnerVerse-AC are pretrained exclusively on large-scale AGIBOT embodiments. For DreamDojo, we use the officially released version post-trained on the AGIBOT embodiment. We further fine-tune GE-Sim 2.0 on the same RichInteraction training split for a data-matched comparison, denoted as \emph{GE-Sim 2.0}$^{\ast}$. Each model observes the first four frames of a held-out episode and predicts the next $300$ frames conditioned on the corresponding sequence of recorded actions from that episode.
\input{tables/main}
\paragraph{Evaluation Metrics.}
Following prior benchmarks~\citep{yue2025ewmbench,liao2026genie,zhang2026qwen}, we measure both visual quality and action consistency (Tab.~\ref{tab:video_generation}). Specifically, Scene Consistency, PSNR, and SSIM quantify visual appearance, whereas Trajectory HSD, Dynamics, and nDTW measure action consistency; EWMScore aggregates Scene Consistency, nDTW, and normalized PSNR into an overall score. Detailed metric definitions are given in Appendix~\ref{app:evaluation_metrics}.

\input{figures/video_generation}
\paragraph{Comparisons.}
As shown in Tab.~\ref{tab:video_generation}, Dual-Sim achieves the best EWMScore of $64.67$, improving over \emph{GE-Sim 2.0}$^{\ast}$ by $5.56$ points and DreamDojo by $19.68$ points.
The substantial gains in PSNR and SSIM indicate that Dual-Sim achieves better scene appearance.
The action consistency metrics demonstrate more accurate adherence to the given actions.
Qualitatively, Dual-Sim remains closely aligned with the ground-truth arm pose (Fig.~\ref{fig:video_generation_qualitative}(a)), preserves a consistent embodiment structure without rollout deformation (Fig.~\ref{fig:video_generation_qualitative}(b)), and accurately captures object interactions during grasping (Fig.~\ref{fig:video_generation_qualitative}(c)), whereas baselines suffer from positional drift, structural distortion, and failed object states.

\input{tables/ablation}
\paragraph{Ablation on Kinematic Seeding.}
We compare three mechanisms for incorporating sim-video. \emph{Input Conditioning} concatenates the sim-video with the model input, while \emph{Feature Conditioning} injects sim-video features into intermediate layers.
Both treat simulated motion as an auxiliary condition to be interpreted by the generative model.
In contrast, Dual-Sim uses kinematic seeding to construct a hybrid transport source.
As shown in Tab.~\ref{tab:kinematic_seeding_ablation}, this design performs best across all three metrics, indicating that directly anchoring the transport source better preserves the simulated motion prior while retaining the flexibility needed to further refine that motion during transport.

\input{figures/state_horizon}
\paragraph{Proprioceptive State Accuracy.}
Following GE-Sim 2.0, we post-train a state expert on top of \emph{GE-Sim 2.0}$^{\ast}$ for a fair comparison.
We report mean absolute error (MAE) averaged uniformly over all $16$ state dimensions across the same $100$ evaluation episodes. Dual-Sim reduces the overall state MAE by $8.5\%$ relative to \emph{GE-Sim 2.0}$^{\ast}$, showing an advantage in long-horizon stability.
As shown in Fig.~\ref{fig:state_long_horizon}, \emph{GE-Sim 2.0}$^{\ast}$ exhibits pronounced error accumulation over time, whereas Dual-Sim remains stable.
These results indicate that Dual-Sim performs better in long-horizon action following and mitigates autoregressive drift.

\Needspace{8\baselineskip}
\subsection{Cross-Embodiment Evaluation}
\input{figures/cross_embodiment}
\input{tables/cross-embodiment}
\paragraph{Protocol and Metrics.}
We further investigate whether Dual-Sim enables a single, shared model to generalize across multiple robot embodiments.
To this end, we conduct the evaluation on three embodiments used for training (ARX-X5, Aloha-AgileX, and UR5-WSG), as well as on the Franka-Panda embodiment that is held out from training, across a total of $13$ manipulation tasks from RoboTwin~\citep{chen2026robotwin}.
Specifically, Dual-Sim is jointly trained on the three training embodiments and is then directly evaluated on the held-out Franka-Panda embodiment without any adaptation. For comparison, we adopt \emph{GE-Sim 2.0}$^{\ast}$ as the baseline, which is trained on the same data as Dual-Sim. Note that all episodes used for evaluation are unseen during training.
We report two complementary metrics: \emph{Embodiment SSIM}, which measures the visual fidelity of the generated robot embodiment, and \emph{Trajectory Accuracy}, which measures how consistently the generated motion follows the input actions overall.

\paragraph{Comparisons.} As shown in Tab.~\ref{tab:cross_embodiment}, Dual-Sim improves over the baseline on all metrics across all embodiments, including both the three seen embodiments and the held-out one.
Importantly, on the unseen Franka-Panda embodiment, Emb.\ SSIM increases from $39.04$ to $60.23$, and Traj.\ Acc.\ improves from $14.59$ to $32.52$.
The baseline confuses the visually similar ARX-X5 and Aloha-AgileX embodiments in Fig.~\ref{fig:cross_embodiment_qualitative}(a), produces distorted robot geometry for UR5-WSG in Fig.~\ref{fig:cross_embodiment_qualitative}(b), and fails to produce valid predictions for the unseen Franka-Panda in Fig.~\ref{fig:cross_embodiment_qualitative}(c).
In contrast, Dual-Sim preserves embodiment-specific structure and generates motion consistent with the input actions across both the three seen embodiments and the unseen Franka-Panda.

\subsection{Policy Evaluation with Dual-Sim}
\label{xr:sec:closed_loop_evaluation}

\input{figures/policy_evaluation}
We next assess whether Dual-Sim can serve as a reliable simulator for the closed-loop evaluation of real-world robot policies. To this end, we compare the policy success rates obtained in simulation with those obtained in the real world across five manipulation tasks. Experiments are conducted on a bimanual YAM Ultra1 platform (two 6-DoF arms with grippers and three camera views), with both Dual-Sim and \emph{GE-Sim 2.0}$^{\ast}$ fine-tuned on YAM Ultra1 demonstrations. The full experimental protocol is given in Appendix~\ref{xr:app:evaluation_protocol}.

\paragraph{Policies and Tasks.}
We evaluate $\pi_0$~\citep{black2025pi0}, $\pi_{0.5}$~\citep{black2025pi05}, and Diffusion Policy (DP)~\citep{chi2023diffusionpolicy} on five tasks:
\textit{Place Bread}, \textit{Place Banana}, \textit{Pass Spatula},
\textit{Flip Bread}, and \textit{Load Container}. Task definitions and examples are given in Appendix~\ref{xr:app:evaluation_task_definitions} and Fig.~\ref{xr:fig:evaluation_tasks}.
While $\pi_0$ and $\pi_{0.5}$ are multi-task language-conditioned policies, DP is trained per task.
We then quantitatively compare the real and simulated success rates across all $15$ task--policy pairs via Pearson correlation, least-squares regression, and mean absolute error (MAE).

\paragraph{Success-Rate Correlation.}
Fig.~\ref{xr:fig:closed_loop_agreement} shows a positive correlation between real-world and Dual-Sim success rates.
Compared with \emph{GE-Sim 2.0}$^{\ast}$, Dual-Sim achieves higher Pearson correlation
($0.9168$ vs.\ $0.8122$) and lower success-rate MAE
($13.3$ vs.\ $20.3$ percentage points).
These results indicate that Dual-Sim faithfully reflects real-world performance trends, supporting its effectiveness as a reliable proxy for real-world closed-loop policy evaluation tasks.
\subsection{Improving Policies with World Simulator}
\label{xr:sec:policy_improvement}

We assess whether trajectories generated by Dual-Sim can serve as effective training data for real-world policies. To this end, we post-train $\pi_0$ with real and generated trajectories and evaluate it on the real robot across four manipulation tasks, with quantitative results shown in Fig.~\ref{xr:fig:augmentation_results}.

\input{figures/policy_training}
\paragraph{Tasks and Setting.}
We adopt four tasks: \textit{Place Apple}, \textit{Place Pomegranate},
\textit{Place Bun}, and \textit{Sweep Sponge}.
\textit{Real only} is $\pi_0$ fine-tuned using only real demonstrations,
with 20 demonstrations per task. Its success rate is measured
by directly evaluating this policy in the real world.

We then post-train $\pi_0$ using the same real demonstrations augmented with trajectories
generated by \emph{GE-Sim 2.0}$^{\ast}$ or Dual-Sim, yielding \textit{Real + GE-Sim 2.0$^{\ast}$}
and \textit{Real + Dual-Sim}, respectively.
Each world simulator generates $30$ trajectories per task, and all policies are jointly trained across all four tasks, starting from the same initial checkpoint prior to evaluation.

We evaluate real-world success rate (SR) with manual completion judgment, keeping the initial scene configuration and object placement
as consistent as possible for each task to ensure a fair comparison.
Detailed task definitions, training configuration, and qualitative evaluation examples are given in Appendices~\ref{xr:app:posttraining} and~\ref{xr:app:posttraining_evaluation}.

\paragraph{Results.}
$\pi_0$ under \textit{Real + Dual-Sim} achieves a mean real-world SR of $79.5\%$, substantially outperforming \textit{Real only} ($37.7\%$) and \textit{Real + GE-Sim 2.0$^{\ast}$} ($54.9\%$) (Fig.~\ref{xr:fig:augmentation_results}). \textit{Real + Dual-Sim} outperforms both baselines across all four tasks, spanning fruit placement, container interaction, and tool use. In contrast, \emph{GE-Sim 2.0}$^{\ast}$ yields limited gains on contact-rich tasks such as \textit{Sweep Sponge}. On \textit{Place Bun}, which requires placing the bun inside the air-fryer basket and closing its drawer, Dual-Sim data raises SR to $84.6\%$ compared with $46.2\%$ for \emph{GE-Sim 2.0}$^{\ast}$. These results indicate that Dual-Sim provides higher-quality, physically grounded trajectories for downstream policy training.

%% file: tables/main.tex
\begin{table}[t]
    \centering
    \caption{{Action-conditioned video generation on AGIBOT WORLD 2026 RichInteraction.} We compare Dual-Sim against four baselines ($^{\ast}$: fine-tuned on our training split). Scene Cons.\ denotes Scene Consistency, and bold highlights the best result under each evaluation metric.
    }
    \label{tab:video_generation}
    \small
    \setlength{\tabcolsep}{4pt}
    \renewcommand{\arraystretch}{1.2}
    \fittable{%
    \begin{tabular}{@{}lccccccc@{}}
        \toprule
        \multirow{2}{*}{Method}
        & \multirow{2}{*}{EWMScore $\uparrow$}
        & \multicolumn{3}{c}{Visual Quality}
        & \multicolumn{3}{c}{Action Consistency} \\
        \cmidrule(lr){3-5} \cmidrule(lr){6-8}
        &
        & Scene Cons.\ $\uparrow$
        & PSNR (dB) $\uparrow$
        & SSIM $\uparrow$
        & HSD $\uparrow$
        & Dynamics $\uparrow$
        & nDTW $\uparrow$ \\
        \midrule
        Ctrl-World
        & 49.54 & \textbf{88.94} & 15.82 & 56.67 & 11.99 & 3.52 & 14.47 \\

        EnerVerse-AC
        & 49.30 & 84.08 & 15.49 & 57.30 & 15.81 & 6.91 & 19.55 \\

        DreamDojo
        & 44.99 & 76.57 & 14.51 & 54.97 & 12.84 & 8.40 & 16.93 \\

        GE-Sim 2.0
        & 52.48 & 86.55 & 17.86 & 67.25 & 16.96 & 12.54 & 19.88 \\

        \midrule
        \emph{GE-Sim 2.0}$^{\ast}$
        & 59.11 & 85.10 & 18.84 & 67.38 & 31.74 & 14.70 & 38.40 \\

        \textbf{Dual-Sim}
        & \textbf{64.67} & 87.42 & \textbf{21.56} & \textbf{74.90}
        & \textbf{33.65} & \textbf{16.84} & \textbf{44.99} \\
        \bottomrule
    \end{tabular}%
    }
\end{table}

%% file: figures/video_generation.tex
\begin{figure}[t]
    \centering
    \includegraphics[width=\linewidth]{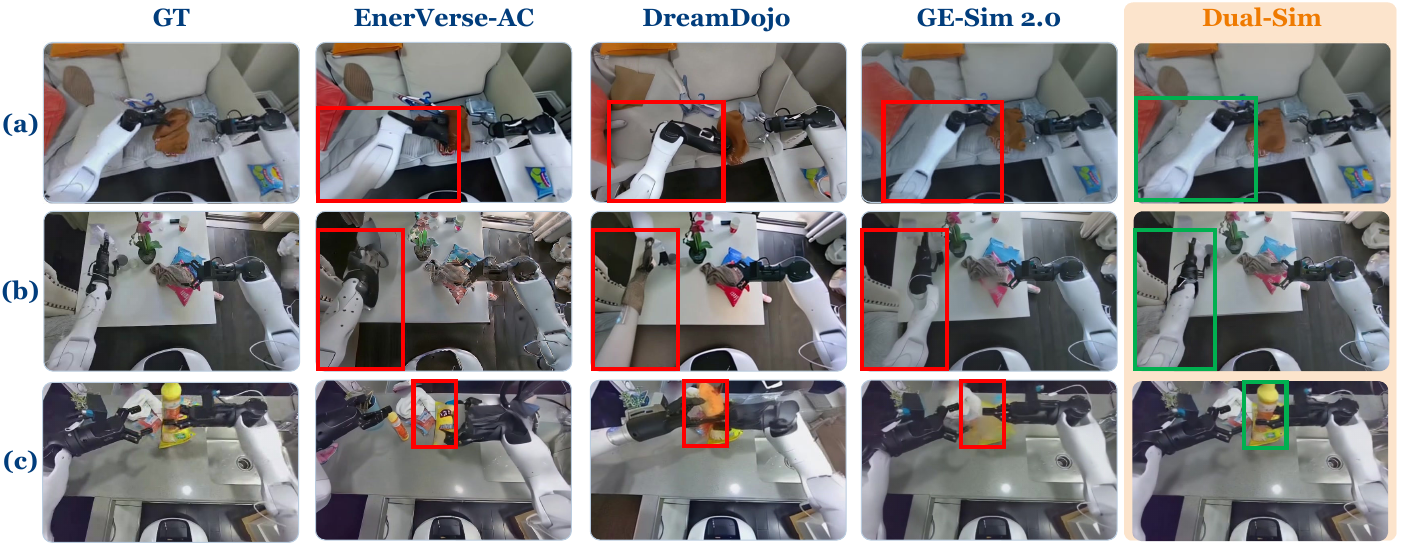}
    \caption{\textbf{Qualitative results of video generation.}
    Dual-Sim demonstrates (a) more accurate robot kinematics, (b) more consistent embodiment appearance, and (c) more physically plausible object interactions across long-horizon generated video rollouts.}
    \label{fig:video_generation_qualitative}
\end{figure}

%% file: tables/ablation.tex
\Needspace{11\baselineskip}
\begin{wraptable}{r}{0.55\linewidth}
\vspace{-1.75bp}
\footnotesize
\centering
\caption{\textbf{Ablation on kinematic seeding.}
Variants differ only in how the sim-video is incorporated into the generative model.}
\label{tab:kinematic_seeding_ablation}
\setlength{\tabcolsep}{4pt}
\renewcommand{\arraystretch}{1.3}
\begin{tabular*}{\linewidth}{@{\extracolsep{\fill}}lccc@{}}
\toprule
Method
& PSNR $\uparrow$
& SSIM $\uparrow$
& \makecell{Trajectory\\nDTW $\uparrow$} \\
\midrule
\makecell[l]{Input Conditioning}
& 19.90 & 70.50 & 40.13 \\
\makecell[l]{Feature Conditioning}
& 19.95 & 68.94 & 38.40\\
\makecell[l]{\textbf{Dual-Sim}}
& \textbf{21.56} & \textbf{74.90} & \textbf{44.99} \\
\bottomrule
\end{tabular*}
\end{wraptable}

%% file: figures/state_horizon.tex
\Needspace{15\baselineskip}
\begin{wrapfigure}{r}{0.50\linewidth}
\vspace{-13.5bp}
    \centering
    \includegraphics[width=0.85\linewidth,trim=0 0 99bp 13.5bp,clip]{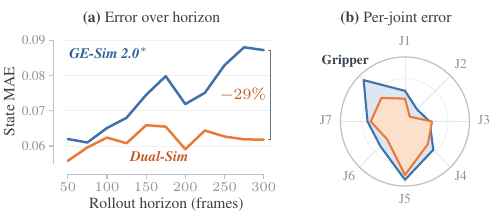}
    \caption{\textbf{Proprioception Drift.}
    Dual-Sim accumulates substantially less state error over long horizons.}
    \label{fig:state_long_horizon}
\end{wrapfigure}

%% file: figures/cross_embodiment.tex
\begin{figure}[t]
\centering
\includegraphics[width=\linewidth]{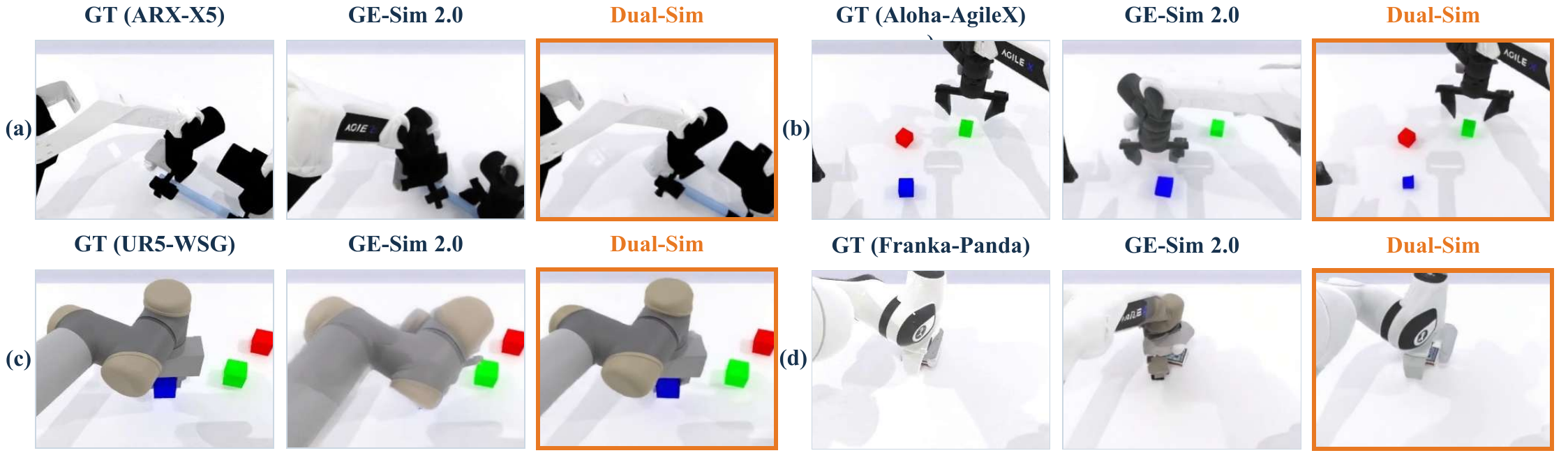}
\caption{\textbf{Qualitative comparisons of cross-embodiment generalization.}
Dual-Sim better preserves em\-bod\-i\-ment-specific structure, visual appearance, and action consistency across both seen and unseen robot embodiments throughout the generated video rollouts.
}
\label{fig:cross_embodiment_qualitative}
\end{figure}

%% file: tables/cross-embodiment.tex
\begin{table}[!t]
    \centering
    \caption{\textbf{Cross-embodiment evaluation on RoboTwin.} ARX-X5, Aloha-AgileX, and UR5-WSG are used for training, while Franka-Panda is held out entirely for zero-shot evaluation without requiring any embodiment-specific fine-tuning or adaptation to this robot.}
    \label{tab:cross_embodiment}
    \setlength{\tabcolsep}{3pt}
    \renewcommand{\arraystretch}{1.3}

    \fittable{%
    \begin{tabular}{@{}lcccccccc@{}}
        \toprule
        \multirow{2}{*}{Method}
        & \multicolumn{2}{c}{ARX-X5}
        & \multicolumn{2}{c}{Aloha-AgileX}
        & \multicolumn{2}{c}{UR5-WSG}
        & \multicolumn{2}{c}{Franka-Panda (Unseen)} \\
        \cmidrule(lr){2-3}
        \cmidrule(lr){4-5}
        \cmidrule(lr){6-7}
        \cmidrule(lr){8-9}

        & Emb.\ SSIM $\uparrow$ & Traj.\ Acc. $\uparrow$
        & Emb.\ SSIM $\uparrow$ & Traj.\ Acc. $\uparrow$
        & Emb.\ SSIM $\uparrow$ & Traj.\ Acc. $\uparrow$
        & Emb.\ SSIM $\uparrow$ & Traj.\ Acc. $\uparrow$ \\
        \midrule

        \emph{GE-Sim 2.0}$^{\ast}$
        & 36.75 & 12.09
        & 44.46 & 17.86
        & 63.09 & 26.16
        & 39.04 & 14.59 \\

        \textbf{Dual-Sim}
        & 60.91 & 27.83
        & 64.40 & 33.19
        & 72.89 & 44.65
        & \textbf{60.23} & \textbf{32.52} \\

        \bottomrule
    \end{tabular}
    }
\end{table}

%% file: figures/policy_evaluation.tex
\Needspace{16.5\baselineskip}
\begin{wrapfigure}[15]{r}{0.46\linewidth}
\vspace{-13.75bp}
    \centering
    \includegraphics[width=\linewidth]{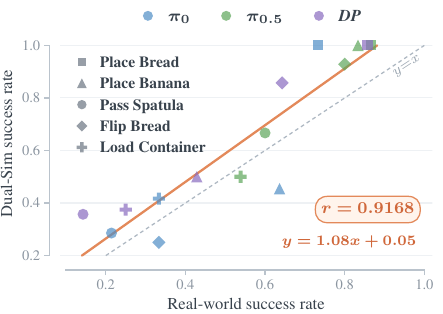}
    \caption{\textbf{Policy evaluation in Dual-Sim.}
    Colors denote policies and shapes denote tasks. The dashed line indicates $y=x$, and the solid line shows the linear fit across all $15$ task--policy pairs.}
    \label{xr:fig:closed_loop_agreement}
\end{wrapfigure}

%% file: figures/policy_training.tex
\Needspace{13\baselineskip}
\begin{wrapfigure}[13]{r}{0.54\linewidth}
\vspace{-12bp}
    \centering
    \includegraphics[width=\linewidth]{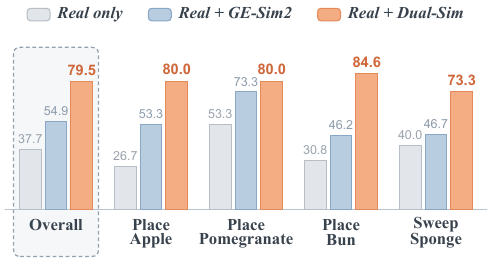}
    \caption{\textbf{Policy training with world simulator.}
    Bars show success rates (\%), with Overall denoting the mean success rate computed across all evaluated tasks.}
    \label{xr:fig:augmentation_results}
\end{wrapfigure}

%% file: sec/5_conclusion.tex
\section{Conclusion}
We present Dual-Sim, a world simulator that interlocks a physics simulator and a generative simulator, combining kinematic and visual fidelity.
Dual-Sim casts world prediction as a conditional transport from simulated kinematics to the target video and proprioceptive state.
This transport is learned by a video-state Mixture-of-Transformers, and its source is built by kinematic seeding.
Experiments show that Dual-Sim surpasses existing methods in action following, cross-embodiment generalization, and proprioceptive state accuracy.
Closed-loop experiments further demonstrate its utility for policy evaluation and training data generation.

%% file: sec/appendix.tex
\appendix

\setcounter{figure}{0}
\setcounter{table}{0}
\setcounter{equation}{0}
\renewcommand{\thefigure}{S\arabic{figure}}
\renewcommand{\thetable}{S\arabic{table}}
\renewcommand{\theequation}{S\arabic{equation}}
\renewcommand{\theHfigure}{S\arabic{figure}}
\renewcommand{\theHtable}{S\arabic{table}}
\renewcommand{\theHequation}{S\arabic{equation}}

\section{Appendix}

\subsection{Additional Related Work on Video World Models}
World models predict the future evolution of an environment conditioned on control signals~\citep{ha2018world,hafner2023mastering}.
Built upon large-scale video generation backbones such as Wan~\citep{wan2025wan} and Cosmos~\citep{agarwal2025cosmos}, modern video world models inherit rich visual and motion priors from internet-scale video data. As a result, they can synthesize diverse interactive environments across video games~\citep{bruce2024genie,valevski2025diffusion}, autonomous driving~\citep{hu2023gaia,gao2024vista,gao2023adaptive}, and robotic manipulation~\citep{yang2024learning,zhu2025irasim,gao2026dreamdojo,zheng2026omnivta,liu2026touch}.
Despite their strong visual realism, generated rollouts frequently violate physical principles~\citep{bansal2025videophy,motamed2026generative,kang2025how}, exhibiting issues such as implausible object dynamics, geometric distortion, and gradual drift from commanded actions over long horizons.
To mitigate these failures, recent works explore several strategies for incorporating physical constraints into video generation: guiding synthesis with explicit physical priors as in PhysGen~\citep{liu2024physgen}, PhysDreamer~\citep{zhang2024physdreamer}, and MotionCraft~\citep{montanaro2024motioncraft}; refining prompts via LLM-based physical reasoning at inference time as in PhyT2V~\citep{xue2025phyt2v} and DiffPhy~\citep{zhang2025think}; or aligning generative features with latent physical representations as in VideoREPA~\citep{zhang2026videorepa} and PHANTOM~\citep{Shen_2026_CVPR}.

In the context of robotic manipulation, Dual-Sim takes a complementary, tightly coupled approach by interlocking a physics simulator with a generative world model. Rather than relying solely on prompt-level reasoning or latent physical alignment, Dual-Sim delegates explicit robot kinematics and proprioceptive state computation to the physics simulator, while leveraging the generative world model to synthesize photorealistic backgrounds, object appearance, and contact-dependent refinements. Through kinematic seeding and a shared video-state flow, the two components reinforce each other to produce physically grounded, visually faithful manipulation rollouts.

\subsection{Implementation Details}
Dual-Sim instantiates the video-state Mixture-of-Transformers (Sec.~\ref{sec:mot-architecture}) with two $28$-layer Transformer experts that exchange features at every block via bidirectional residual cross-attention ($\mathrm{CA}_V$ and $\mathrm{CA}_S$). The video expert is initialized from Cosmos 2.0~\citep{ali2025world}, with $28$ Transformer layers and $16$ attention heads of dimension $128$ per layer, operating in the latent space of a frozen pretrained video encoder $\mathcal E$ and decoder $\mathcal D$. The state expert is a $28$-layer Transformer of hidden width $512$ with $16$ attention heads of dimension $32$. We use Isaac Sim~\citep{makoviychuk2021isaac} as the physics simulator to execute commanded actions, compute the sim-state $\widetilde q$, and render the multi-view sim-video $\widetilde V$ alongside the binary robot mask $M$.

For training, we optimize the conditional flow matching objective in Eq.~\ref{eq:transport-objective}, which balances visual velocity supervision inside and outside the robot mask $M$ with equal weight alongside the proprioceptive state velocity loss. All models are trained on $8$ NVIDIA A100 GPUs using the AdamW optimizer with a learning rate of $10^{-4}$ and a batch size of $32$. At inference time, starting from the hybrid source constructed via kinematic seeding (Eqs.~\ref{eq:video-source}--\ref{eq:state-source}), we integrate the coupled video-state ODE (Eq.~\ref{eq:editing-ode}) for $20$ Euler steps and decode the predicted latent $\widehat z$ into the future video $\widehat V=\mathcal D(\widehat z)$.

\subsection{Physics-Simulated Video Example}
\label{app:sim_video_example}

\begin{figure}[tp]
    \centering
    \includegraphics[width=\linewidth]{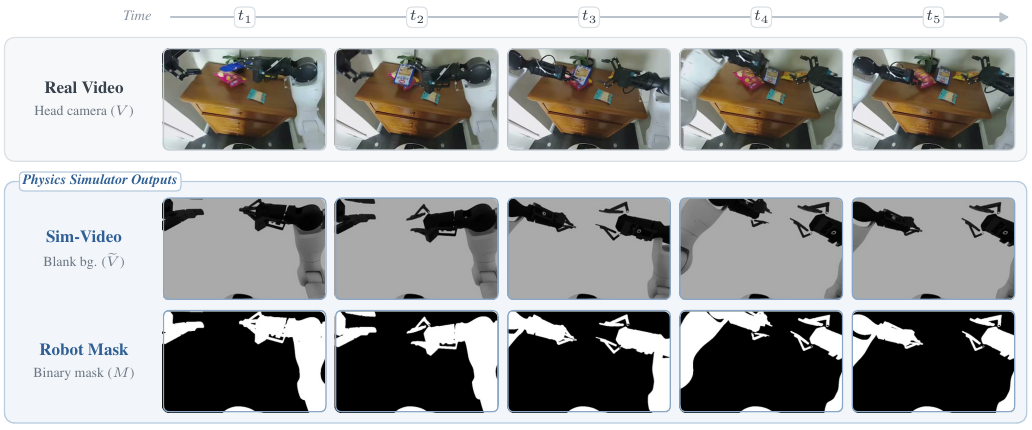}
    \caption{\textbf{Example outputs of the physics simulator.}
    From top to bottom: frames from the real head-camera video, the aligned sim-video $\widetilde V$ rendered against a blank background, and the corresponding binary robot mask $M$. The sim-video provides the robot motion and structure, while objects, background, and interaction effects are left to the generative simulator.}
    \label{fig:sim-video-example}
\end{figure}

Fig.~\ref{fig:sim-video-example} presents a concrete example of the physics-simulator outputs described in Sec.~\ref{sec:dualsim-framework}. Given the initial proprioceptive state $q_0$ and the commanded action sequence $A$, Isaac Sim~\citep{makoviychuk2021isaac} executes the robot motion and renders the embodiment from the same camera viewpoints as the real observations; for clarity, Fig.~\ref{fig:sim-video-example} illustrates the head-camera view aligned frame by frame with the real rollout. By rendering the robot against a blank background, the sim-video $\widetilde V$ isolates pure robot kinematics (including joint motion, link geometry, and embodiment appearance), while leaving scene backgrounds, manipulated objects, and contact dynamics to the generative simulator. Alongside $\widetilde V$, the simulator directly produces the corresponding binary robot mask $M$ at no extra annotation cost, which is subsequently used both to construct the mask-gated source in kinematic seeding (Eq.~\ref{eq:video-source}) and to balance visual supervision inside and outside the robot region during training (Eq.~\ref{eq:transport-objective}).

\subsection{Evaluation Metrics}
\label{app:evaluation_metrics}

We summarize the evaluation metrics used in Tabs.~\ref{tab:video_generation} and~\ref{tab:cross_embodiment}, covering both visual fidelity and action consistency. PSNR is reported in dB, while all other metrics are reported on a $0$--$100$ scale, with higher values indicating better performance.

\paragraph{Scene Consistency.}
Following EWMBench~\citep{yue2025ewmbench}, Scene Consistency measures temporal appearance stability using DINOv2 features. For each generated frame, feature similarity is computed with both the preceding frame and the first frame, capturing short-term temporal smoothness (\eg, absence of frame-to-frame flicker) and long-term appearance consistency across the rollout.

\paragraph{PSNR and SSIM.}
PSNR and SSIM are computed between temporally aligned generated and ground-truth frames to evaluate direct correspondence with the reference video. PSNR measures pixel-level reconstruction fidelity in dB, while SSIM measures local structural similarity (luminance, contrast, and structure) and is scaled to $[0,100]$.

\paragraph{Trajectory HSD, Dynamics, and nDTW.}
Following EWMBench~\citep{yue2025ewmbench}, these metrics evaluate action consistency by comparing YOLO-World-extracted gripper trajectories from generated and ground-truth videos. Trajectory HSD is defined as the reciprocal of the symmetric Hausdorff distance between the two trajectories. Trajectory Dynamics compares their motion statistics using inverse Wasserstein distances between the distributions of gripper speed and speed change, weighted by the ratios of their respective ranges. Trajectory nDTW measures temporal trajectory agreement: given total alignment distance $D$ and alignment path $\pi$, the raw score is the reciprocal of the mean alignment distance, $|\pi|/D$. The raw scores of these three trajectory metrics are then clipped and normalized to the range $[0,100]$ using the corresponding reference maxima of $24.979$, $22.519$, and $50.202$, respectively.

\paragraph{EWMScore.}
Following the AGIBOT World Challenge, EWMScore aggregates Scene Consistency, normalized PSNR, and Trajectory nDTW into a single metric by taking their arithmetic mean, with all three components normalized to the $0$--$100$ scale. By combining temporal stability, pixel-level fidelity, and temporal trajectory alignment, it provides a balanced overall indicator of world-model quality.

\paragraph{Embodiment SSIM.}
Embodiment SSIM measures structural fidelity specifically within the robot region, preventing static background pixels from dominating the score during cross-embodiment evaluation. SAM3 is used to segment the robot foreground in the ground-truth frame, and the resulting mask is applied to both the generated and ground-truth frames. We then compute the SSIM map and average the similarity only over foreground pixels, scaling the resulting score to $[0,100]$.

\paragraph{Trajectory Accuracy.}
Following WorldArena, Trajectory Accuracy evaluates gripper motion in normalized image coordinates using SAM3-based tracking, providing a geometry-agnostic measure of action following across embodiments. Among the left and right ground-truth grippers, we select the trajectory with the larger spatial extent and compare it with the corresponding generated trajectory using fastDTW. Given total alignment distance $D$ and alignment path $\pi$, the raw score is $|\pi|/D$; invalid generated trajectories receive a score of zero. The final metric is normalized as
\[
100\,\operatorname{clip}\left(\frac{|\pi|/D}{40.854},\,0,\,1\right).
\]

\begin{figure}[tp]
    \centering
    \includegraphics[width=\linewidth]{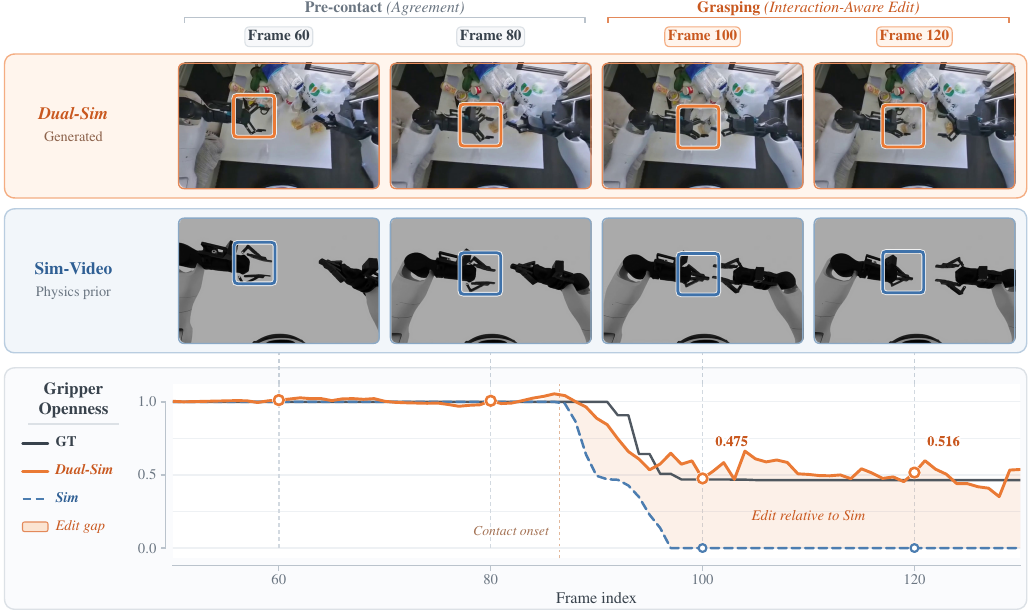}
    \caption{\textbf{Dual-Sim edits the simulated gripper trajectory.} Generated (top) and simulated (middle) frames align with the gripper openness trajectories below (lightly smoothed trends with a local fluctuation band for Dual-Sim; annotated numbers report exact per-frame openness). Dual-Sim predicts a partial opening closer to GT, while Sim closes fully. Orange shading highlights the edit relative to Sim.}
    \label{fig:state-editing}
\end{figure}

\subsection{Further Analysis of Video-State Generation}

\paragraph{Interaction-Aware Refinement of the Simulation Prior.}
A potential concern with kinematic seeding is that it may overly constrain the generated embodiment to follow the simulated trajectory, leaving limited flexibility for interaction-dependent corrections. To examine this, we consider a representative bottle-grasping sequence in which Dual-Sim must adapt the idealized simulation prior to the inferred physical interaction. As shown in Fig.~\ref{fig:state-editing}, prior to contact (frames 60 and 80), the simulated, predicted, and ground-truth gripper states closely agree. Once grasping occurs, however, the simulated gripper closes completely, whereas the real gripper remains partially open around the bottle. Because kinematic seeding injects controlled noise into both $\widetilde z$ and $\widetilde q$ (Eqs.~\ref{eq:video-source}--\ref{eq:state-source}) and the state expert attends to visual scene features via $\mathrm{CA}_S$ (Eq.~\ref{eq:mot-exchange}), Dual-Sim departs from the simulated trajectory and predicts a gripper opening substantially closer to the ground truth. At frame 100, the predicted openness is $0.475$, compared with $0.469$ for GT and $0$ for Sim; at frame 120, the corresponding values are $0.516$, $0.465$, and $0$. The orange-shaded region highlights this interaction-induced correction relative to the simulation trajectory. This transition from close agreement before contact to adaptive correction during grasping confirms that kinematic seeding serves as an editable physical prior rather than a rigid constraint, allowing Dual-Sim to reconcile simulated kinematics with real scene interactions.

\Needspace{17\baselineskip}
\begin{wrapfigure}{r}{0.42\linewidth}
\vspace{-3.25bp}
    \centering
    \includegraphics[width=0.86\linewidth]{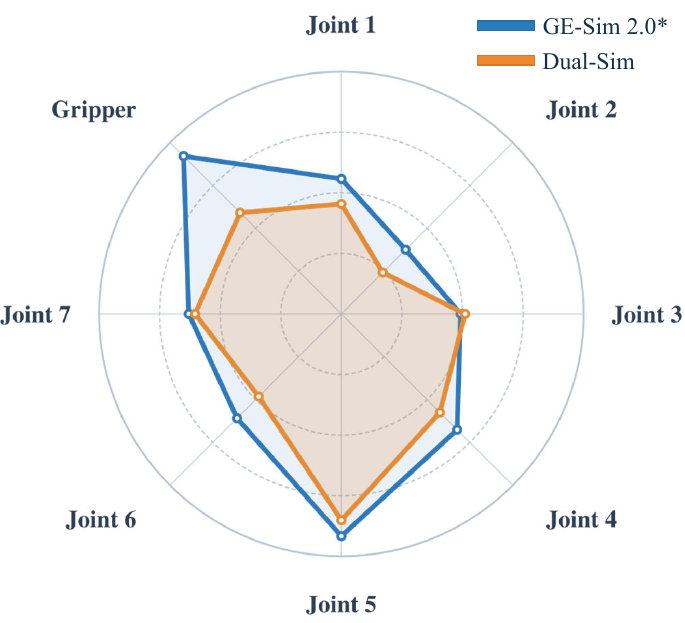}
    \caption{\textbf{Per-joint proprioceptive state error.} Comparison of joint-wise MAE over the second half of evaluation rollouts, where accumulated errors are most pronounced.}
    \label{fig:joint-wise-state-accuracy}
\end{wrapfigure}
\paragraph{Per-Joint Proprioceptive State Accuracy.}
Beyond the temporal error curves in Fig.~\ref{fig:state_long_horizon}, we further analyze proprioceptive state accuracy at the joint level, focusing on the latter half of each rollout where autoregressive error accumulation becomes most evident. As shown in Fig.~\ref{fig:joint-wise-state-accuracy}, Dual-Sim consistently reduces MAE across nearly all joints compared with the baseline, indicating stronger long-horizon state fidelity across the entire embodiment. The improvement is particularly pronounced for the gripper dimensions, whose states are tightly coupled with contact events and object geometry rather than free-space kinematics alone. By exchanging features with the video expert throughout the shared flow, the state expert can leverage visual scene context to maintain accurate state predictions for these contact-dependent dimensions.

\subsection{Additional Qualitative Results on AGIBOT World}
\begin{figure}[p]
    \centering
    \includegraphics[width=\linewidth,height=0.93\textheight,keepaspectratio]{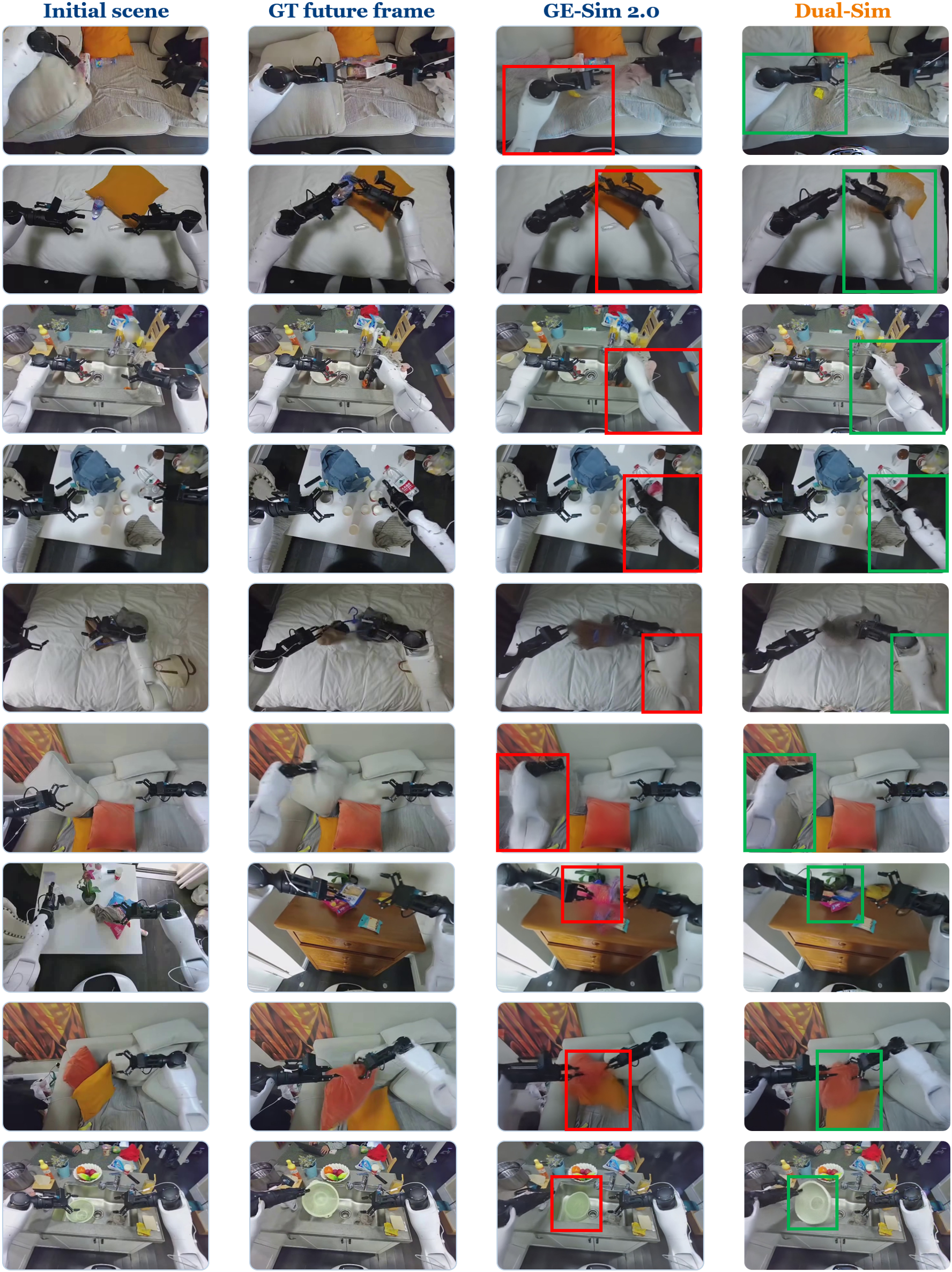}
    \caption{\textbf{Additional qualitative results on AGIBOT World.} Visual comparisons across long-horizon rollouts illustrating kinematic alignment (top), structural consistency (middle), and object interaction fidelity (bottom).}
    \label{fig:AgiBot-Qualitative-Appendix}
\end{figure}

We provide additional qualitative comparisons on the AGIBOT WORLD 2026 RichInteraction benchmark in Fig.~\ref{fig:AgiBot-Qualitative-Appendix} to complement the results in the main paper. In the top two rows, Dual-Sim closely tracks the ground-truth robot configuration throughout long rollouts, whereas the baselines exhibit noticeable kinematic deviations from the commanded actions. In the middle rows, Dual-Sim preserves coherent embodiment geometry and consistent visual appearance over time, while the baselines progressively suffer from structural distortion and visual degradation. In the last three rows, Dual-Sim more faithfully captures the state and motion of manipulated objects, whereas the baselines struggle to model contact-rich object interactions. Together, these visual comparisons support our core design: offloading embodiment kinematics to the physics simulator frees the generative world model to devote greater capacity to scene dynamics and object interactions.

\subsection{Additional Qualitative Results on Cross-Embodiment Generalization}
\begin{figure}[p]
    \centering
    \includegraphics[width=\linewidth,height=0.93\textheight,keepaspectratio]{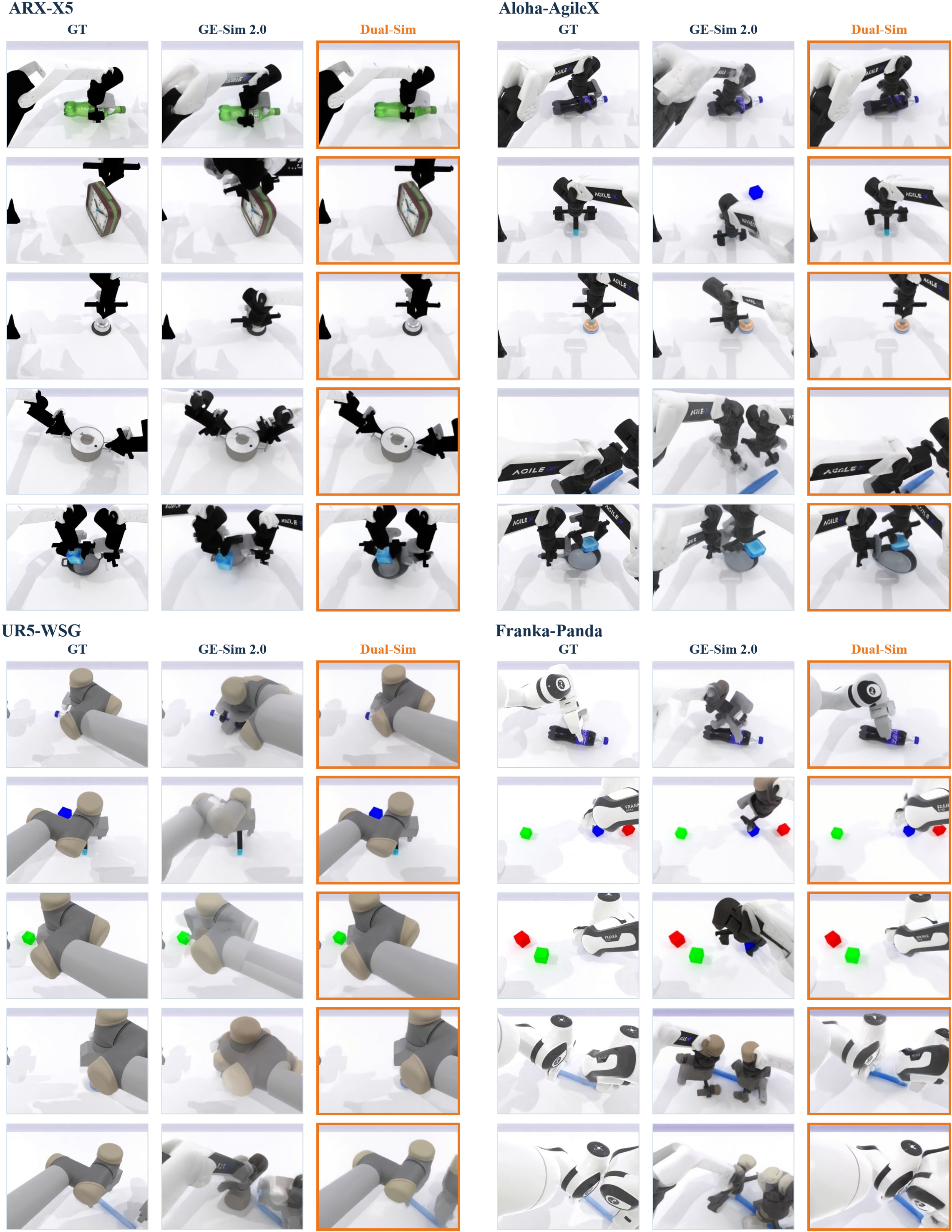}
    \caption{\textbf{Additional qualitative results on cross-embodiment generalization.} Comparisons across seen embodiments (ARX-X5, Aloha-AgileX, UR5-WSG) and the unseen Franka-Panda embodiment.}
    \label{fig:Robotwin-Qualitative-Appendix}
\end{figure}

Additional qualitative comparisons across RoboTwin embodiments are provided in Fig.~\ref{fig:Robotwin-Qualitative-Appendix}, covering both the three seen training embodiments (ARX-X5, Aloha-AgileX, and UR5-WSG) and the held-out Franka-Panda embodiment. Dual-Sim delivers consistent improvements over the baseline across all four platforms. It faithfully preserves embodiment-specific geometry, link appearance, and action-consistent motion, achieving strong zero-shot generalization even on the unseen Franka-Panda. In contrast, the baseline frequently confuses visually similar embodiments (such as ARX-X5 and Aloha-AgileX), produces distorted robot structures, and degrades substantially on the unseen embodiment. These results confirm that kinematic seeding provides an embodiment-agnostic interface between physical kinematic priors and a shared generative world model.

\providecommand{\xrAppFigure}[3]{%
  \includegraphics[width=\linewidth,height=0.84\textheight,keepaspectratio]{figures/vla_closed_loop/#1.pdf}%
}

\subsection{Closed-Loop Policy Training and Evaluation}
\label{xr:app:closed_loop_training_evaluation}

We further detail the two closed-loop applications of Dual-Sim: evaluating trained policies via closed-loop rollout and generating synthetic trajectories for policy post-training.

\paragraph{Robot Setup.}
\label{xr:app:robot_setup}
We conduct real-world experiments on a tabletop bimanual platform comprising two YAM Ultra1 robotic arms from I2RT, each with six actuated joints and a parallel gripper ($14$ state/action dimensions in total). Three RealSense RGB cameras provide a head view of the workspace and one wrist-mounted view per arm, recorded at $640\times480$ resolution and a nominal frame rate of $30$\,fps. This three-view visual stream and $14$-dimensional proprioceptive state align directly with the input--output interface of Dual-Sim. Both Dual-Sim and \emph{GE-Sim 2.0}$^{\ast}$ are fine-tuned on collected YAM Ultra1 demonstrations prior to closed-loop evaluation and trajectory generation.

\subsubsection{Closed-Loop Policy Evaluation}
\label{xr:app:evaluation_protocol}
\begin{figure}[tp]
\centering
\includegraphics[width=\linewidth]{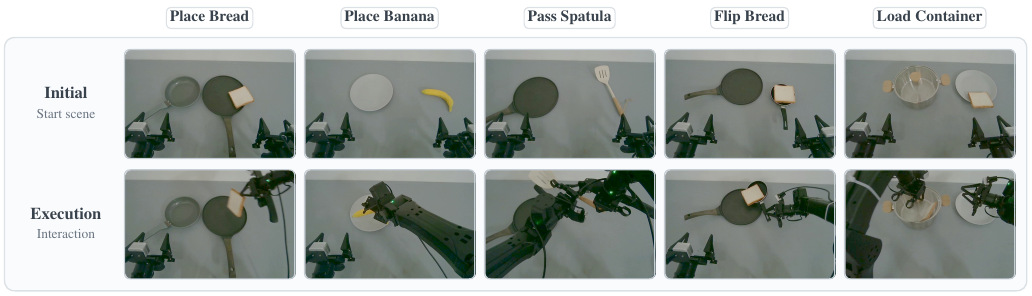}
\caption{\textbf{Policy evaluation tasks on the YAM platform.}
Real demonstrations of the five evaluation tasks, covering object placement,
handover, and bimanual manipulation.}
\label{xr:fig:evaluation_tasks}
\end{figure}

\paragraph{Task Definitions.}
\label{xr:app:evaluation_task_definitions}
We evaluate the policies on five robotic manipulation tasks that span single-arm placement, bimanual handover, tool-mediated transfer, and articulated container manipulation, using the following language instructions (illustrated in Fig.~\ref{xr:fig:evaluation_tasks}):
\textit{Place Bread} (``Move bread from the large pan to the small pan'');
\textit{Place Banana} (``Pick up a banana and place it on the plate'');
\textit{Pass Spatula} (``Hand a spatula from the right arm to the left arm, then place it'');
\textit{Flip Bread} (``Tilt the small pan to transfer bread into the large pan''); and
\textit{Load Container} (``Open the pot with the left arm, place bread inside with the right arm, and close the lid'').

\paragraph{Evaluation Protocol.}
We evaluate $\pi_0$, $\pi_{0.5}$, and Diffusion Policy (DP) on the five tasks above, targeting $15$ trials per task--policy pair in both the real world and Dual-Sim. To ensure a fair comparison, each simulated rollout starts from a matched initial observation and proprioceptive state paired with the physical trial. At each step, the policy outputs an action sequence conditioned on the current observation and state; Dual-Sim executes these actions to predict the subsequent three-view video and proprioceptive state, which are fed back to the policy to form a closed loop. Rollout outcomes are manually labeled as success or failure based on completion of the instructed task.

\paragraph{Success-Rate Correlation and Numerical Agreement.}
\label{xr:app:correlation_analysis}
We evaluate agreement across all $15$ task--policy pairs, weighting each pair equally. For task $t$ and policy $p$, let $x_{tp}\in[0,1]$ and $y_{tp}\in[0,1]$ denote the real-world and simulated success rates, respectively. We report Pearson correlation $r$ to measure linear association, Spearman rank correlation $\rho$ (with average ranks for ties) to assess task-ranking consistency, and percentage-point (pp) error metrics defined as

\[
\begin{gathered}
\mathrm{MAE}=\frac{100}{N}\sum_{t,p}|y_{tp}-x_{tp}|,\\
\mathrm{Bias}=\frac{100}{N}\sum_{t,p}(y_{tp}-x_{tp}),\quad N=15.
\end{gathered}
\]
Positive bias indicates a higher success rate in simulation than in the real world. In Fig.~\ref{xr:fig:closed_loop_agreement}, the solid line shows the unweighted ordinary least-squares regression of $y$ on $x$, while $y=x$ denotes exact numerical agreement. Tab.~\ref{xr:tab:correlation_metrics} reports the pooled and per-policy metrics.

\begin{table}[!htbp]
\centering
\caption{\textbf{Dual-Sim success-rate association and agreement.}
The pooled row uses all 15 task--policy pairs. Individual-policy rows
are computed across the five tasks.
Bias is the success rate in Dual-Sim minus that in the real world.
Errors are given in percentage points (pp).}
\label{xr:tab:correlation_metrics}
\setlength{\tabcolsep}{10pt}
\renewcommand{\arraystretch}{1.2}
\begin{tabular}{lccccc}
\toprule
Policy & $N$ & Pearson $r$ & Spearman $\rho$ & MAE (pp) & Bias (pp) \\
\midrule
All & 15 & 0.9168 & 0.9278 & 13.3 & +9.2 \\
$\pi_0$ & 5 & 0.8277 & 0.8208 & 13.7 & +3.1 \\
$\pi_{0.5}$ & 5 & 0.9900 & 0.9747 & 10.7 & +9.1 \\
DP & 5 & 0.9780 & 1.0000 & 15.4 & +15.4 \\
\bottomrule
\end{tabular}
\end{table}

Tab.~\ref{xr:tab:correlation_metrics} summarizes the pooled and per-policy metrics. Across all three policies, simulated success rates correlate positively with real-world performance: Pearson $r$ reaches $0.9900$ for $\pi_{0.5}$, $0.9780$ for DP, and $0.8277$ for $\pi_0$. Notably, DP achieves a Spearman rank correlation of $\rho=1.0000$, preserving the exact difficulty ordering across all five tasks. Overall, Dual-Sim captures task-dependent performance trends for both multi-task language-conditioned VLA policies and single-task DP models.

\Needspace{17\baselineskip}
\begin{wrapfigure}{r}{0.46\linewidth}
\vspace{-13.75bp}
\centering
\includegraphics[width=\linewidth]{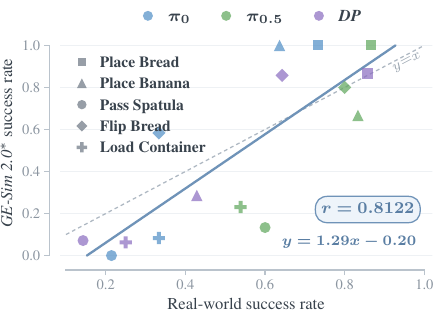}
\caption{\textbf{Policy evaluation in \emph{GE-Sim 2.0}$^{\ast}$.}
Simulated success rates from \emph{GE-Sim 2.0}$^{\ast}$ are compared against the same real-world reference
used for Dual-Sim across five tasks and three policies.
The dashed line marks $y=x$, and the solid line shows the corresponding least-squares regression fit.}
\label{xr:fig:gesim2_correlation}
\end{wrapfigure}
\paragraph{Comparison with \emph{GE-Sim 2.0}$^{\ast}$.}
\label{xr:app:gesim2_comparison}
We compare \emph{GE-Sim 2.0}$^{\ast}$ and Dual-Sim on the same $15$ task--policy pairs against the same real-world reference, computing \emph{GE-Sim 2.0}$^{\ast}$ success rates from manually annotated closed-loop rollouts (Fig.~\ref{xr:fig:gesim2_correlation}). Dual-Sim outperforms \emph{GE-Sim 2.0}$^{\ast}$ across every agreement metric: it achieves higher Pearson correlation ($0.9168$ vs.\ $0.8122$), higher Spearman rank correlation ($0.9278$ vs.\ $0.8395$), and substantially lower MAE ($13.3$ vs.\ $20.3$ percentage points). These improvements indicate that Dual-Sim's kinematic fidelity translates into both more reliable relative rankings and closer absolute success-rate estimates during closed-loop evaluation.

\subsubsection{Qualitative Policy Evaluation}
\label{xr:app:qualitative_evaluation}
\begin{figure}[!t]
\centering
\xrAppFigure{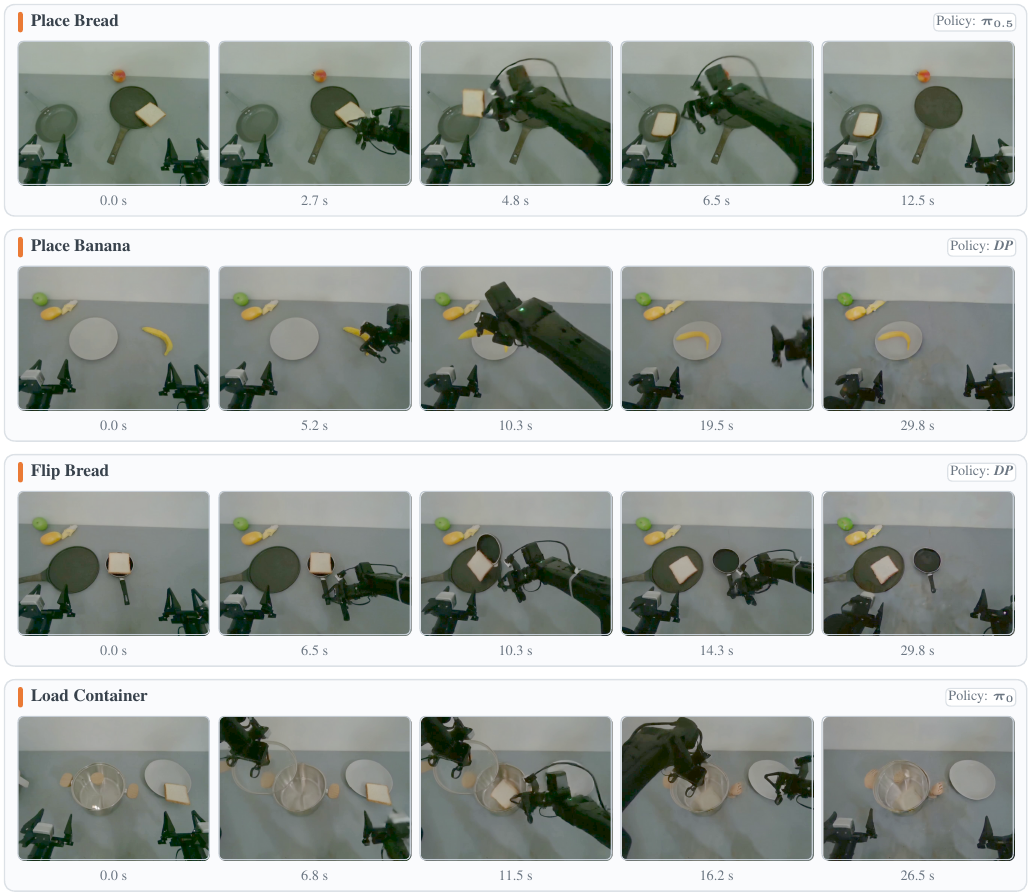}
  {Dual-Sim closed-loop rollouts across four evaluation tasks.}
  {Place Bread, Place Banana, Flip Bread, and Load Container.}
\caption{\textbf{Closed-loop policy execution in Dual-Sim.}
Five-frame chronological rollouts for \textit{Place Bread}, \textit{Place Banana}, \textit{Flip Bread}, and \textit{Load Container} show grasping, transport, pan-mediated transfer, and coordinated lid manipulation within single closed-loop executions.}
\label{xr:fig:qual_eval_grasp}
\end{figure}

Fig.~\ref{xr:fig:qual_eval_grasp} illustrates closed-loop rollouts in Dual-Sim for object placement and bimanual manipulation. In \textit{Place Bread} and \textit{Place Banana}, the robot grasps, transports, and releases the target object into the receiving container. In \textit{Flip Bread}, tilting the held pan smoothly transfers the bread into the larger pan, while \textit{Load Container} proceeds sequentially through lid opening, bread placement, and lid closing. Together, these examples show that Dual-Sim faithfully synthesizes multi-stage manipulation rollouts within a single closed-loop execution.

\begin{figure}[p]
\centering
\includegraphics[width=.98\linewidth]{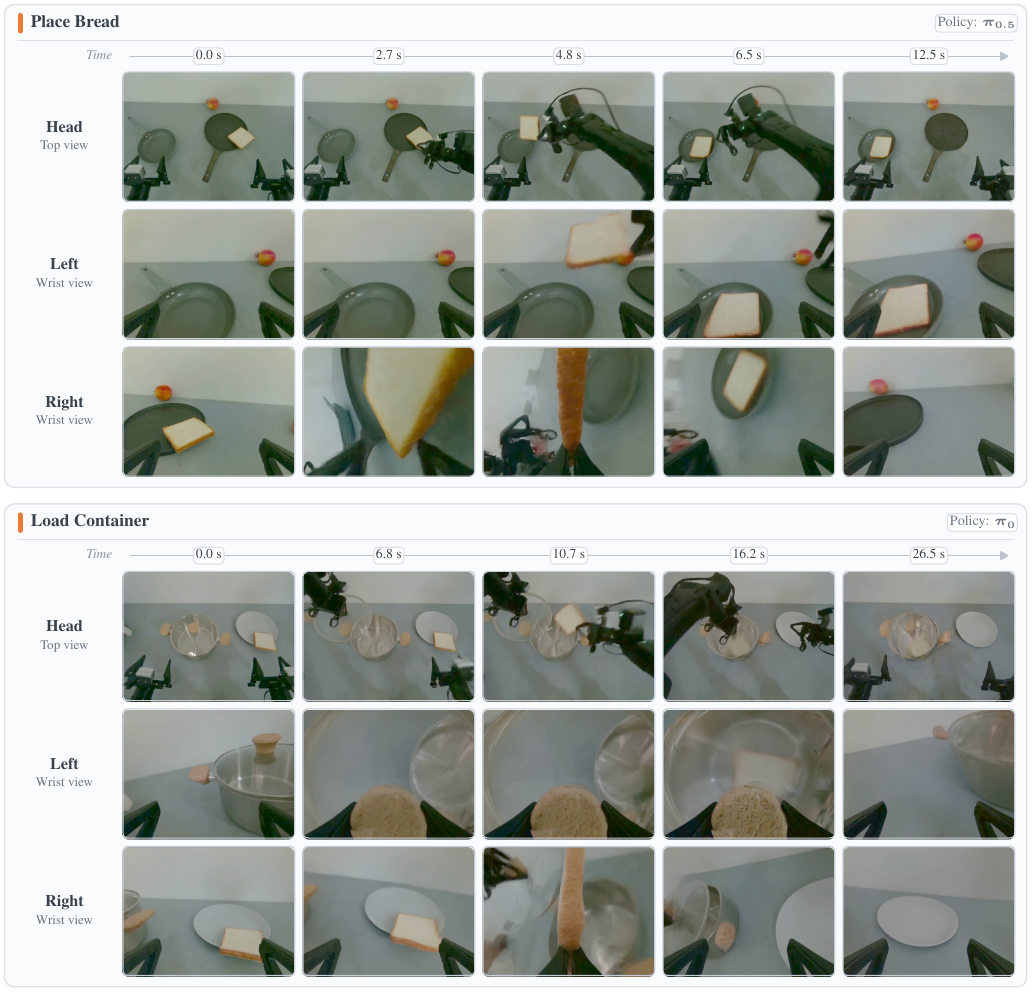}
\caption{\textbf{Multi-view observations of key interactions in Dual-Sim.}
Synchronized Head, Left Wrist, and Right Wrist views (five frames each) for \textit{Place Bread} ($\pi_{0.5}$, top) and \textit{Load Container} ($\pi_0$, bottom). In \textit{Place Bread}, the wrist views reveal the held bread and receiving pan during transfer; in \textit{Load Container}, the left-wrist view reveals bread inside the pot at 16.2\,s despite partial occlusion in the head view.}
\label{xr:fig:multiview_bread}
\end{figure}

\paragraph{Multi-View Observations at Key Interactions.}
\label{xr:app:multiview_interactions}
Fig.~\ref{xr:fig:multiview_bread}
shows head and wrist views from closed-loop executions in Dual-Sim.
For \textit{Place Bread}, the right-wrist view shows the held bread and the left-wrist
view shows the receiving pan. During placement in \textit{Load Container},
the left-wrist view reveals bread inside the pot while the arm partially
occludes the head view. Together, the three views make grasping and
placement visible when a single camera cannot show the full interaction.

\subsubsection{Policy Post-Training}
\label{xr:app:posttraining}
We assess the utility of synthetic trajectories generated by Dual-Sim on four manipulation tasks: \textit{Place Apple}, \textit{Place Pomegranate}, \textit{Place Bun}, and \textit{Sweep Sponge}. As a baseline, \textit{Real only} fine-tunes $\pi_0$ solely on $20$ real demonstrations per task. For data augmentation, we post-train $\pi_0$ using the same real demonstrations combined with trajectories generated by \emph{GE-Sim 2.0}$^{\ast}$ or Dual-Sim, yielding \textit{Real + GE-Sim 2.0$^{\ast}$} and \textit{Real + Dual-Sim}, respectively. All policies are jointly trained across the four tasks and evaluated in the real world.

\begin{figure}[p]
\centering
\includegraphics[width=\linewidth]{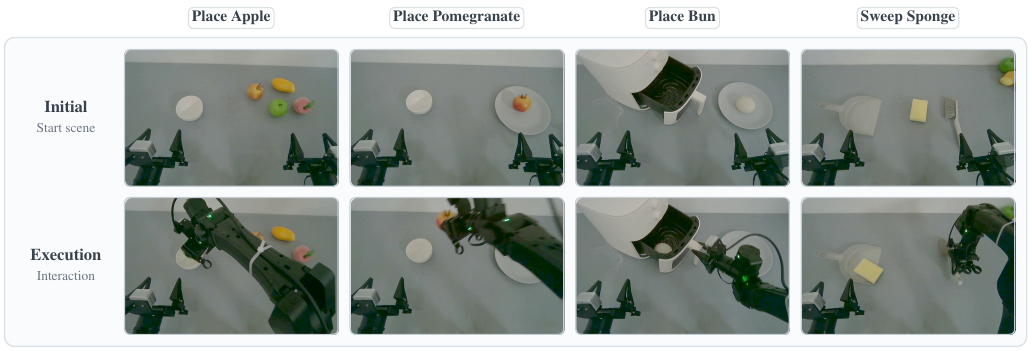}
\caption{\textbf{Tasks for policy post-training.}
Real demonstrations of \textit{Place Apple}, \textit{Place Pomegranate}, \textit{Place Bun}, and
\textit{Sweep Sponge}, covering fruit placement, drawer closure, and tool use.}
\label{xr:fig:augmentation_tasks}
\end{figure}

\paragraph{Task Definitions.}
\label{xr:app:posttraining_task_definitions}
The four post-training tasks cover fruit placement, articulated drawer manipulation, and tool use (Fig.~\ref{xr:fig:augmentation_tasks}):
\textit{Place Apple} (pick up an apple and place it in the target dish);
\textit{Place Pomegranate} (move a pomegranate into the target bowl);
\textit{Place Bun} (place a steamed bun into the air-fryer basket and push the drawer closed); and
\textit{Sweep Sponge} (use a brush to sweep a sponge into the dustpan).

\paragraph{Data Construction.}
\label{xr:app:wm_adaptation}
\label{xr:app:rollout_generation}
We collect $30$ real-world initial scenes per task ($120$ in total across the four tasks) as starting observations. Starting from these initial scenes, we roll out a shared reference VLA policy in closed loop inside each world simulator (\emph{GE-Sim 2.0}$^{\ast}$ and Dual-Sim) and retain $30$ successful trajectories per task. Because both world models use the same initial scenes, rollout policy, and success-filtering criterion, any downstream difference in post-trained $\pi_0$ performance directly reflects the fidelity of the generated visual and proprioceptive trajectories. The generated rollouts are exported in the same format as real demonstrations, comprising three camera views, $14$-dimensional proprioceptive states and action targets, and language task instructions (Tab.~\ref{xr:tab:posttraining_data}).

\begin{table}[!htbp]
\centering
\caption{\textbf{Dataset composition for policy post-training.}
Each augmentation condition combines the same real demonstrations with
trajectories from the corresponding world model.}
\label{xr:tab:posttraining_data}
\setlength{\tabcolsep}{10pt}
\renewcommand{\arraystretch}{1.2}
\begin{tabular}{lccc}
\toprule
Task & Real demos. & \emph{GE-Sim 2.0}$^{\ast}$ & Dual-Sim \\
\midrule
Place Apple & 20 & 30 & 30 \\
Place Pomegranate & 20 & 30 & 30 \\
Place Bun & 20 & 30 & 30 \\
Sweep Sponge & 20 & 30 & 30 \\
\midrule
Total & 80 & 120 & 120 \\
\bottomrule
\end{tabular}
\end{table}

\paragraph{Training Configuration.}
\label{xr:app:vla_posttraining_controls}
Both \textit{Real + GE-Sim 2.0$^{\ast}$} and \textit{Real + Dual-Sim} jointly post-train $\pi_0$ across the four tasks from the same multi-task checkpoint using the standard flow-matching objective. Sampling is balanced across tasks, and within each task training samples are drawn uniformly from the combined pool of real demonstrations and generated trajectories. Each sample supervises a $30$-step action chunk on a $30$\,Hz time grid, using observation-relative joint targets and absolute gripper targets.

\begin{figure}[!t]
\centering
\includegraphics[width=.98\linewidth]{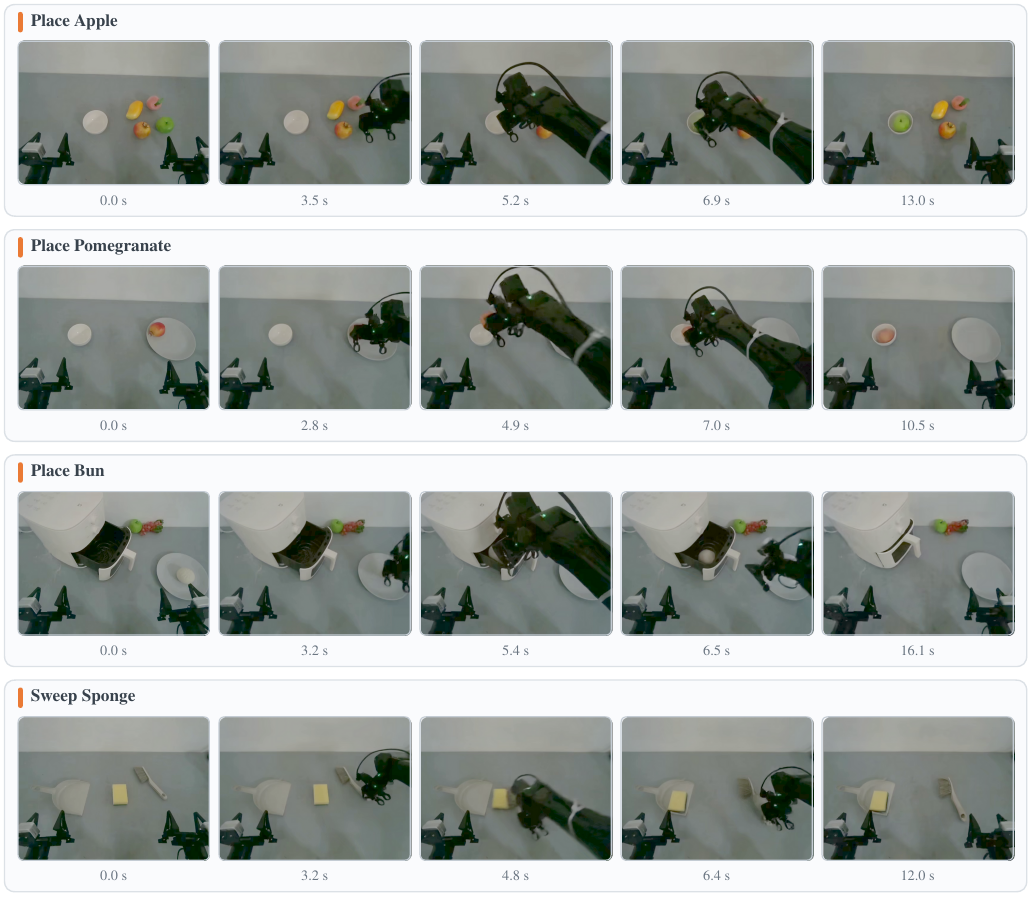}
\caption{\textbf{Generated training trajectories in Dual-Sim.}
Representative five-frame rollouts used for policy post-training across all four tasks: fruit placement (\textit{Place Apple}, \textit{Place Pomegranate}), air-fryer placement with drawer closure (\textit{Place Bun}), and tool-mediated sweeping (\textit{Sweep Sponge}).}
\label{xr:fig:qual_generated_data}
\end{figure}

\clearpage
\paragraph{Qualitative Examples of Generated Training Data.}
\label{xr:app:generated_data}
Fig.~\ref{xr:fig:qual_generated_data} shows representative Dual-Sim rollouts used for policy post-training. \textit{Place Apple} and \textit{Place Pomegranate} depict clean pick-and-place transport into target containers, while \textit{Place Bun} and \textit{Sweep Sponge} capture multi-stage drawer closure and brush--sponge contact interactions, providing coherent visual-action supervision across the diverse manipulation stages of these four post-training tasks.

\subsubsection{Evaluation in the Real World after Post-Training}
\label{xr:app:posttraining_evaluation}
Each policy is evaluated in up to $15$ real-world trials per task, with task completion judged manually as success or failure. Tab.~\ref{xr:tab:posttraining_results} reports the per-task and four-task mean success rates.

\noindent\begin{minipage}{\linewidth}
\centering
\captionof{table}{\textbf{Evaluation of the three policies in the real world.}
Per-task success rates (\%) together with the four-task mean are reported for all three evaluated policies.}
\label{xr:tab:posttraining_results}
\small
\setlength{\tabcolsep}{10pt}
\begin{tabular}{lccc}
\toprule
Task & Real only & Real + \emph{GE-Sim 2.0}$^{\ast}$ & Real + Dual-Sim \\
\midrule
Place Apple & 26.7\% & 53.3\% & \textbf{80.0\%} \\
Place Pomegranate & 53.3\% & 73.3\% & \textbf{80.0\%} \\
Place Bun & 30.8\% & 46.2\% & \textbf{84.6\%} \\
Sweep Sponge & 40.0\% & 46.7\% & \textbf{73.3\%} \\
\midrule
Mean & 37.7\% & 54.9\% & \textbf{79.5\%} \\
\bottomrule
\end{tabular}
\end{minipage}
\clearpage

In Fig.~\ref{xr:fig:augmentation_results}, \textit{Overall} denotes the unweighted mean of the four task success rates, dashed lines mark the \textit{Real only} reference, and arrows indicate absolute gains in percentage points. Across all four tasks, \textit{Real + Dual-Sim} consistently outperforms \textit{Real + GE-Sim 2.0$^{\ast}$}, with gains of $26.7$, $6.7$, $38.5$, and $26.7$ percentage points on \textit{Place Apple}, \textit{Place Pomegranate}, \textit{Place Bun}, and \textit{Sweep Sponge}, respectively. The largest improvement appears on \textit{Place Bun}, where success rate rises from $46.2\%$ to $84.6\%$ on a multi-stage task requiring both object placement and drawer closure. Averaged across all four tasks, mean success rate increases from $54.9\%$ with \emph{GE-Sim 2.0}$^{\ast}$ data to $79.5\%$ with Dual-Sim data.

\begin{figure}[!ht]
\centering
\xrAppFigure{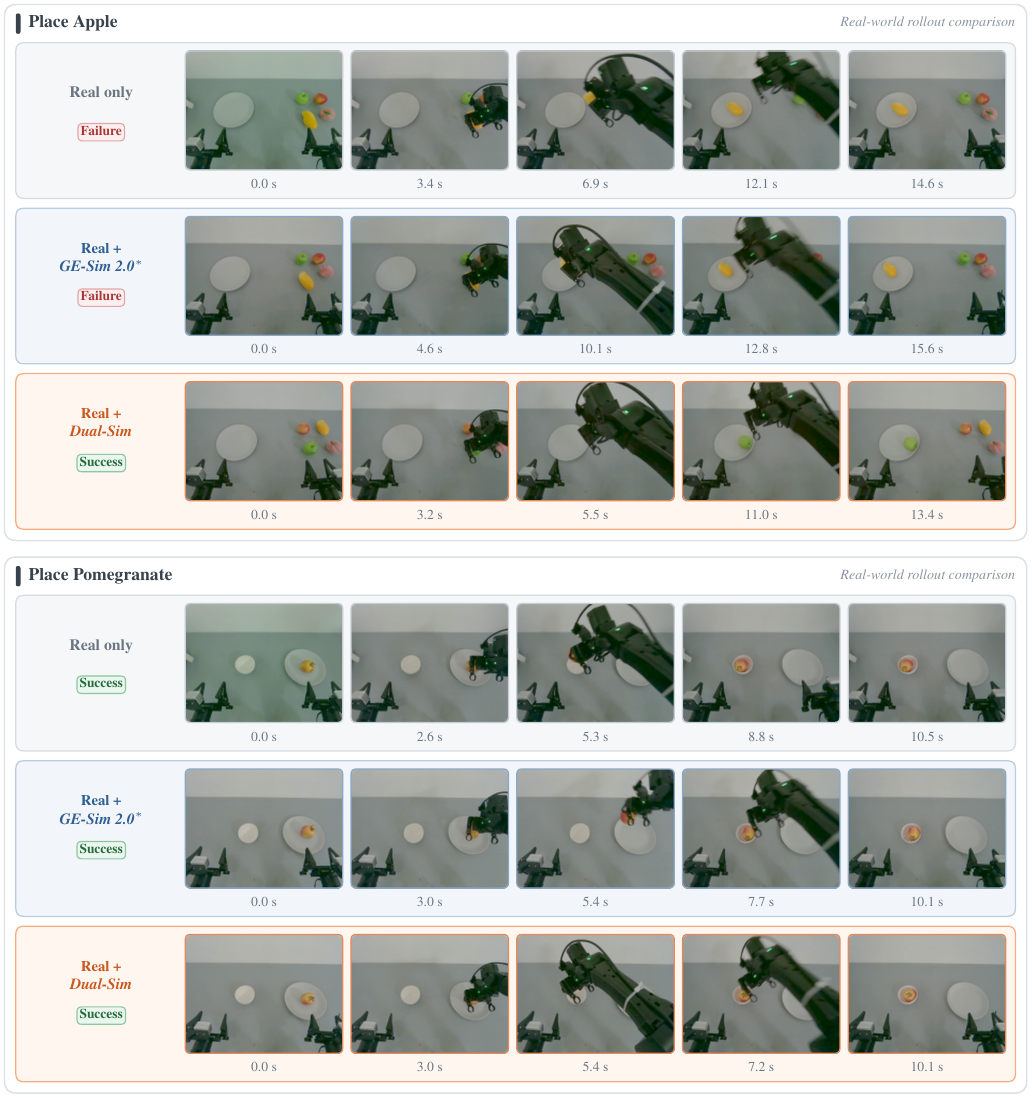}
  {Physical Place Apple and Place Pomegranate under the three policy conditions.}
  {Three rows per task: Real only / Real + \emph{GE-Sim 2.0}$^{\ast}$ / Real + Dual-Sim.}
\caption{\textbf{Execution in the real world on Place Apple and Place Pomegranate.}
Each task compares three rows (top to bottom: \textit{Real only}, \textit{Real + GE-Sim 2.0$^{\ast}$}, and \textit{Real + Dual-Sim}) with \textit{Success}/\textit{Failure} outcome badges on the left.
In the displayed apple trials, \textit{Real only} and \textit{Real + GE-Sim 2.0$^{\ast}$} place a yellow distractor in the dish, while \textit{Real + Dual-Sim} places the apple.
All three pomegranate trials succeed.}
\label{xr:fig:qual_posttraining_objects}
\end{figure}

\begin{figure}[tp]
\centering
\xrAppFigure{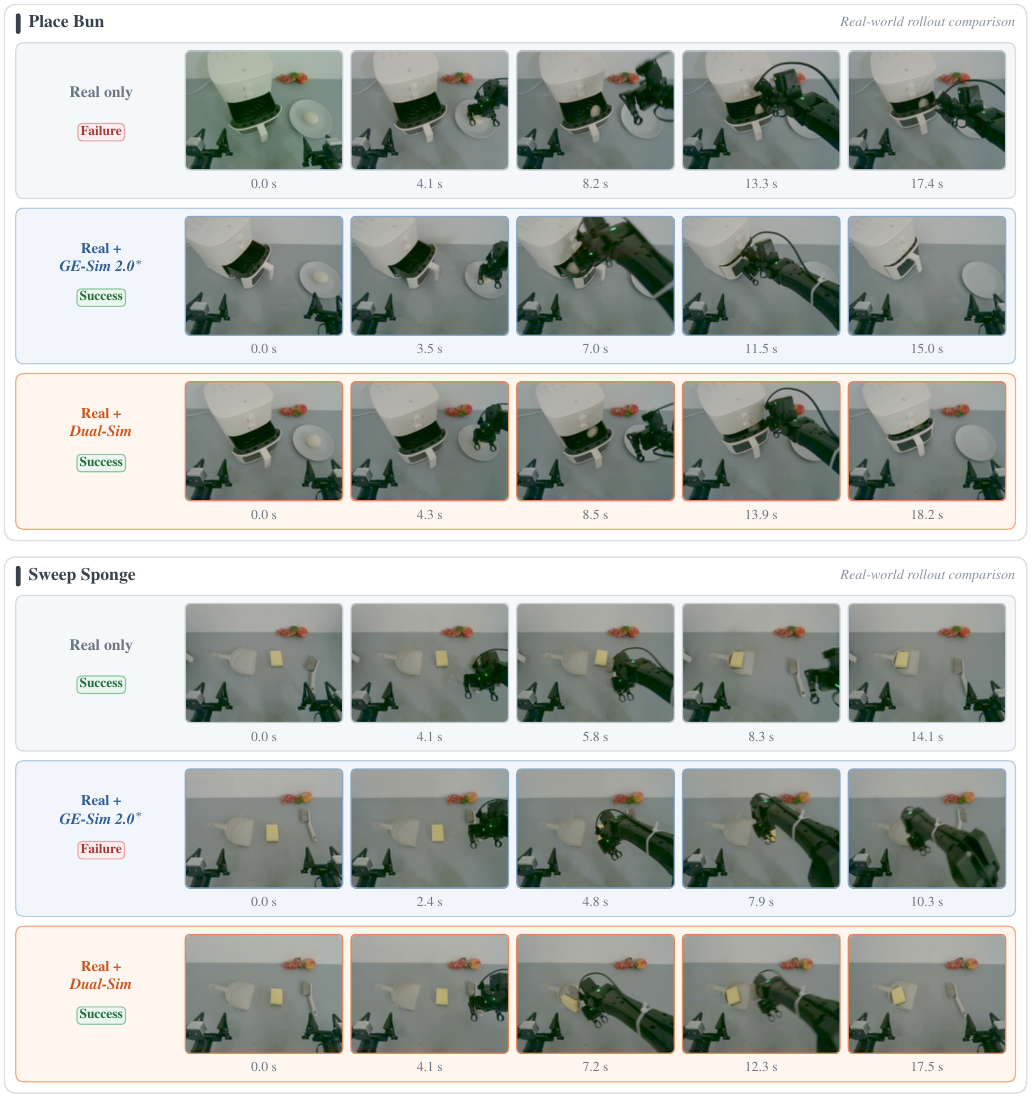}
  {Physical Place Bun and Sweep Sponge under the three policy conditions.}
  {Three rows per task: Real only / Real + \emph{GE-Sim 2.0}$^{\ast}$ / Real + Dual-Sim.}
\caption{\textbf{Execution in the real world on Place Bun and Sweep Sponge.}
Layout and outcome badges follow Fig.~\ref{xr:fig:qual_posttraining_objects}.
In the displayed bun trials, \textit{Real only} leaves the drawer open after
placement, while both post-trained policies close it. In \textit{Sweep Sponge},
\textit{Real + GE-Sim 2.0$^{\ast}$} leaves the sponge outside the dustpan, while \textit{Real only}
and \textit{Real + Dual-Sim} complete the transfer.}
\label{xr:fig:qual_posttraining_contact}
\end{figure}

Figs.~\ref{xr:fig:qual_posttraining_objects} and~\ref{xr:fig:qual_posttraining_contact} illustrate real-world rollouts of the three policies. In \textit{Place Apple}, \textit{Real + Dual-Sim} correctly selects and places the apple rather than a yellow distractor; in \textit{Place Bun} and \textit{Sweep Sponge}, it reliably completes the final drawer-closing and sweeping motions required for task success.

